\documentclass[10pt,twocolumn,letterpaper]{article}

\usepackage[pagenumbers]{cvpr}
\usepackage[T1]{fontenc}
\usepackage{graphicx}
\usepackage{float}
\usepackage{placeins}
\usepackage{cuted}
\usepackage{booktabs}
\usepackage{tabularx}
\usepackage{array}
\usepackage{amsmath,amssymb}
\usepackage{microtype}
\usepackage{xcolor}
\definecolor{cvprblue}{rgb}{0.21,0.49,0.74}
\usepackage{chapterbib}
\usepackage[pagebackref,breaklinks,colorlinks,allcolors=cvprblue]{hyperref}
\usepackage{url}
\DeclareRobustCommand{\module}[1]{\textbf{\upshape #1}}
\newcommand{\ours}{\textup{\textsc{SpatialMem}}}
\newcommand{\revsi}{ReVSI}
\newcommand{\sqa}{SQA3D}
\newcommand{\scanqa}{ScanQA}
\newcommand{\mem}{\mathcal{M}}
\newcommand{\vid}{\mathcal{V}}
\newcommand{\vox}{\mathcal{O}}
\newcommand{\ind}[1]{\mathbb{1}\!\left[#1\right]}
\newcommand{\norm}[1]{\left\lVert#1\right\rVert}

\newcolumntype{Y}{>{\raggedright\arraybackslash}X}
\newcolumntype{P}[1]{>{\raggedright\arraybackslash}p{#1}}
\title{SpatialMem: Object-Level 3D Memory Boosts Spatial Understanding from Monocular Videos}
\makeatletter
\patchcmd{\@maketitle}{\vskip .375in}{\vskip 0pt}{}{}
\patchcmd{\@maketitle}{\vspace*{24pt}}{\vspace*{6pt}}{}{}
\patchcmd{\@maketitle}{\vspace*{12pt}}{\vspace*{0pt}}{}{}
\makeatother
\author{%
  You Li\textsuperscript{2}\quad
  Kaiwen Duan\textsuperscript{3}\quad
  Lingxi Xie\textsuperscript{3}\quad
  Pengfei Chen\textsuperscript{3}\\
  Xinyue Huo\textsuperscript{3}\quad
  Jiannan Ge\textsuperscript{3}\quad
  Sida He\textsuperscript{3}\quad
  Honggang Qi\textsuperscript{2}\quad
  Qi Tian\textsuperscript{1,3,*}\\[4pt]
  {\normalsize\textsuperscript{1}\,Guangdong Laboratory of Artificial Intelligence and Digital Economy (SZ)}\\
  {\normalsize\textsuperscript{2}\,University of Chinese Academy of Sciences}\\
  {\normalsize\textsuperscript{3}\,Huawei Technologies Ltd.}\\[2pt]
  {\small\textsuperscript{*}Corresponding author: Qi Tian
  (\href{mailto:tian.qi1@huawei.com}{\textcolor{black}{tian.qi1@huawei.com}}).}%
}
\hypersetup{pdfauthor={You Li, Kaiwen Duan, Lingxi Xie, Pengfei Chen, Xinyue Huo, Jiannan Ge, Sida He, Honggang Qi, Qi Tian}}

\hypersetup{pdftitle={SpatialMem: Object-Level 3D Memory Boosts Spatial Understanding from Monocular Videos}}
\begin{document}
\begin{cbunit}
\raggedbottom
\maketitle

\begin{strip}
    \centering
    \includegraphics[width=0.84\linewidth]{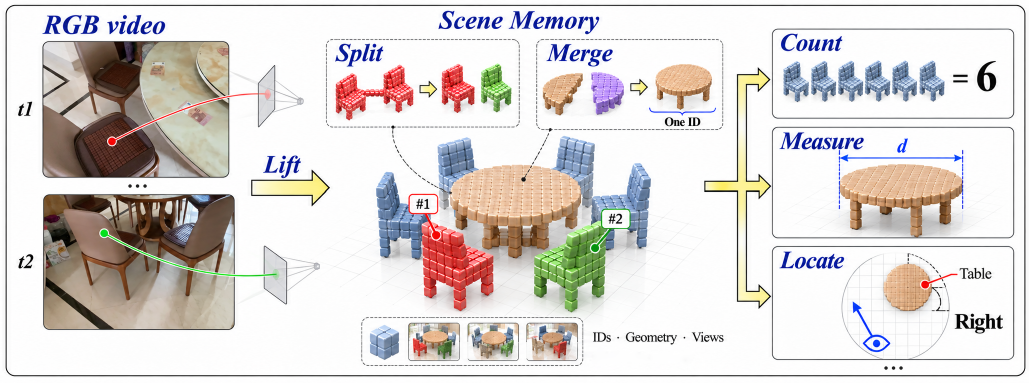}
    \captionsetup{hypcap=false}
    \captionof{figure}{\textbf{From monocular observations to reusable object-level 3D memory.}
    \textbf{Left:} Predicted geometry associates observations across views.
    \textbf{Center:} Cross-view evidence separates different objects and consolidates fragments of the same object. Each instance retains its observed geometry and supporting views.
    \textbf{Right:} The memory supports counting, measurement, and relative-position queries.
    RGB frames, occupancy, and count are from Figure~\ref{fig:qualitative-paired}(a); metric and directional readouts are schematic.}
    \label{fig:pipeline}
\captionsetup{hypcap=true}
\end{strip}

\begin{abstract}
Monocular reconstruction can fuse adjacent objects into one 3D candidate or fragment a single object into several candidates. We introduce \ours{}, which uses cross-view visual evidence to resolve these identity errors and organize objects and their geometric support into a reusable 3D memory. Cross-view refinement separates connected objects and consolidates fragmented instances for explicit spatial programs and learned question answering. A trainable readout integrates object attributes and pooled appearance into a frozen vision-language model. Using up to 300 sampled RGB frames per video, \ours{} achieves a seven-task average of 65.3\% on \revsi{} and leads the compared methods in counting, absolute distance, relative distance, and room area. With fixed query programs, the complete refinement pipeline improves counting MRA by 20.9 percentage points over the candidate baseline. Learned readout improves Qwen3-VL-8B exact match by 5.4 and 2.3 percentage points on \sqa{} and \scanqa{}, respectively.

\end{abstract}

\section{Introduction}
\label{sec:intro}

Spatial understanding from monocular video requires recognizing objects across viewpoints and reasoning about their locations, dimensions, and relationships~\citep{vsibench,vlm3r}. A reusable scene memory retains these observations as a scene representation that vision-language models (VLMs) can reuse across questions.

Open3DIS and MaskClustering aggregate cross-view masks into 3D instances~\citep{open3dis,maskclustering}, while 3D-Mem and EPM organize visual snapshots and entity records for embodied reasoning and planning~\citep{threedmem,epm}. With reconstruction models now recovering shared geometry directly from RGB~\citep{dust3r,vggt,da3}, we focus on \textbf{constructing explicit object-level 3D scene memory from monocular video to enhance spatial understanding in VLMs}. Predicted depth and camera poses place cross-view observations in a shared coordinate system, but reconstruction artifacts and occlusion can connect neighboring objects or fragment a single object. This calls for combining 3D geometry with cross-view visual evidence to distinguish instances and associate observations of the same object, providing queryable 3D evidence for VLMs to reason about scene layouts and spatial relations.

We introduce \ours{}, which uses cross-view evidence to refine object identities in predicted monocular geometry. A \module{Lifter} associates semantic masks with reconstructed voxels, and a \module{Refiner} separates connected candidates, verifies their categories, and consolidates repeated identities. Each resulting object retains its observed geometry and supporting views. This enables VLMs to reason about distinct object instances and their geometric structure.

\ours{} reconstructs shared geometry once and incrementally caches object records as categories are requested. These reusable records support two forms of spatial reasoning: explicit programs compute answers from stored geometry, while a learned interface integrates structured attributes and pooled appearance features into a frozen VLM. Both interfaces build on the same object identities and geometric support.

Our contributions are threefold.
\textbf{(1) Cross-view identity refinement in predicted monocular geometry.}
We combine mask-support splitting, visual category verification, and fragment identity consolidation to refine instance assignments in predicted geometry, establishing an explicit object-level basis for spatial understanding.
\textbf{(2) Object memory for explicit computation and learned question answering.}
We organize the geometry, supporting views, and structured attributes of refined instances into reusable records. Spatial programs access their geometric support, while a trainable encoder combines structured attributes and pooled appearance features for gated readout by a frozen VLM.
\textbf{(3) Strong spatial computation and improved learned QA.}
\ours{} achieves a seven-task average of 65.3\% on \revsi{} and leads the compared methods in counting, absolute distance, relative distance, and room area.
With query programs fixed, the complete refinement pipeline improves counting, absolute distance, and relative direction by 20.9, 6.5, and 8.2 percentage points over the candidate baseline.
Learned readout improves EM over the memory-free backbone by 5.4 and 2.3 percentage points on \sqa{} and \scanqa{}, respectively.

\section{Related Work}
\label{sec:related}

We organize prior work into three broad, complementary routes according to how spatial information is made available to the reasoning model: direct video encoding, integration into model representations, and explicit scene representations for querying.

\paragraph{Spatial understanding directly from video frames.}
The first route uses video VLMs to answer spatial questions directly from encoded RGB frames.
General-purpose models such as LLaVA-Video and Qwen3-VL provide the visual-language backbone~\citep{llavavideo,qwen3vl}, while spatial supervision and reinforcement learning improve spatial reasoning~\citep{vst,spacer}.
Here, the model must infer spatial relationships from its visual observations, motivating methods that provide more explicit geometric information.

\begin{figure*}[t]
    \centering
    \includegraphics[width=\linewidth]{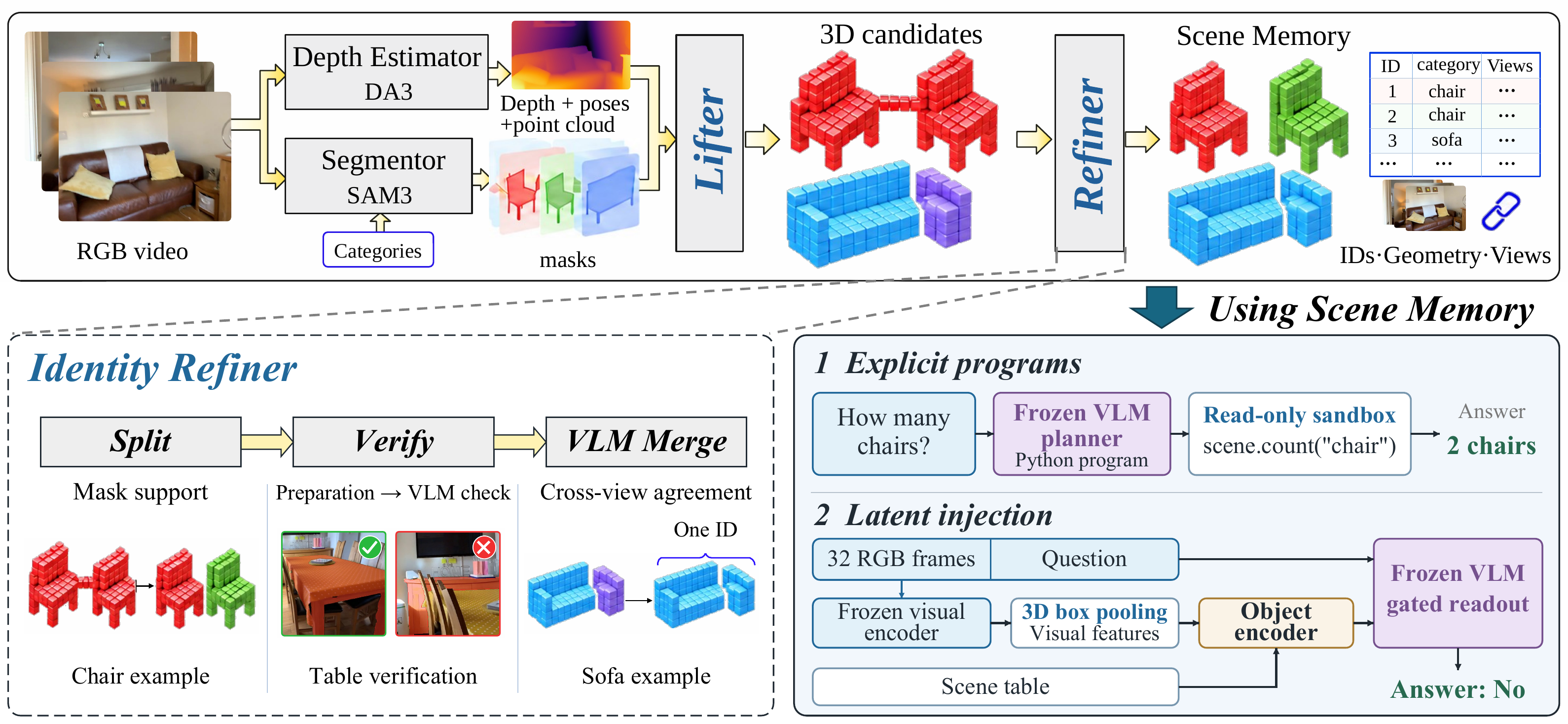}
    \caption{\textbf{Overview of \ours{}.}
    \textbf{(1)} The \module{Lifter} associates predicted geometry and semantic masks to form 3D candidates.
    \textbf{(2)} The \module{Refiner} splits candidates, verifies their categories, and merges candidates representing the same object. Each instance retains its observed geometry and supporting views.
    \textbf{(3)} For each question, the system reuses cached object records and constructs records for newly requested categories before readout.
    \textbf{Explicit programs} query the memory through read-only spatial operations. For \textbf{latent injection}, the \emph{scene table} stores object categories, 3D centers, sizes, and observation support before encoding. The encoder fuses these fields with pooled visual features into one memory vector per object for a frozen VLM.
    Intermediate 3D scenes are schematic.}
    \label{fig:construction-pipeline}
\end{figure*}

\paragraph{Injecting 3D information into model representations.}
The second route strengthens spatial representations through geometric features or 3D supervision.
Spatial-MLLM and VLM-3R fuse visual and geometric features~\citep{spatialmllm,vlm3r}, while SpatioLM uses depth and camera supervision to learn spatial representations~\citep{spatiolm}.
At the object level, ReferIt3D studies language grounding~\citep{referit3d}, and Chat-Scene and LEO use object representations for 3D language understanding and embodied tasks~\citep{chatscene,leo}.
These works motivate interfaces through which language models can access geometry and object information beyond frame features.

\paragraph{Explicit scene representations for spatial reasoning.}
The third route makes spatial evidence available through scene structures that can be inspected, retrieved, or queried.
GPT4Scene establishes global-local correspondence through visual prompting~\citep{gpt4scene}, and SpaceMind++ builds a voxelized cognitive map~\citep{spacemindpp}.
Object construction provides a finer unit of access: 3DETR predicts objects from point clouds~\citep{threedetr}, and ImVoxelNet predicts 3D boxes from RGB images~\citep{imvoxelnet}.
OpenMask3D aggregates multi-view features using 3D instance masks for open-vocabulary queries~\citep{openmask3d}, while Open3DIS and MaskClustering construct instances through cross-view mask aggregation and view consensus~\citep{open3dis,maskclustering}.

To retain scene evidence for subsequent reasoning, memory systems organize these observations into persistent records.
ConceptGraphs stores object point clouds and semantic relations in a scene graph~\citep{conceptgraphs}; 3D-Mem organizes co-visible objects into retrievable snapshots~\citep{threedmem}; DynaMem maintains point-cloud memory as environments change~\citep{dynamem}; and EPM learns to update textual entity states for embodied planning~\citep{epm}.

Access to scene evidence can further be expressed as executable reasoning.
NS-CL jointly learns object concepts and programmatic reasoning~\citep{nscl}, while LEFT combines an LLM interpreter, a differentiable logic executor, and learned grounding~\citep{left}.
VisProg and ViperGPT compose visual modules into programs~\citep{visprog,vipergpt}.
For spatial tasks, Think3D supports interactive 3D operations~\citep{think3d}, R3D queries posed RGB-D video~\citep{r3d}, Flame3D combines editable scene memory with program synthesis~\citep{flame3d}, and S-Agent accumulates evidence through spatial tools and temporal memory~\citep{sagent}.

\paragraph{Our approach.}
Relative to direct frame-based reasoning and representation-level 3D integration, \ours{} retains explicit object identities and geometric support for reuse across questions.
Within scene-construction and memory-based approaches, we target identity errors in predicted monocular geometry.
MaskClustering associates masks through view consensus, while Open3DIS groups regions using geometric overlap and learned feature similarity~\citep{maskclustering,open3dis}.
Our \module{Refiner} splits connected candidates using mask support and adds explicit visual judgments during construction: a VLM verifies candidate categories and, when shared-mask agreement is ambiguous or unavailable, judges whether candidates depict the same object.
These judgments directly reject invalid candidates or consolidate fragmented identities, each retaining observed geometry and supporting views.
Refinement precedes query execution, whose operations leave persistent memory unchanged.
The same records support explicit spatial computation and learned readout that integrates structured attributes and pooled appearance into a frozen VLM.

\section{Method}
\label{sec:method}
\label{sec:method:overview}

\paragraph{Motivation.}
A reusable scene memory should record both which objects are present
and the spatial evidence associated with them. Predicted geometry places observations in a common 3D coordinate system, but geometric connectivity alone
does not reliably establish object identity. Our design therefore uses
geometry to associate observations and cross-view visual evidence to
refine their object assignments, retaining the observed surfaces and
supporting views of the resulting instances.

\paragraph{Overview.}
Given sampled RGB frames $\vid = \{\mathbf{I}_t\}_{t=1}^{T}$ of a static scene,
\ours{} follows the \module{Lifter}--\module{Refiner}--Scene Memory pipeline in
Figure~\ref{fig:construction-pipeline}. Shared geometry is reconstructed
once. Explicit queries request coarse categories from the question's object descriptions; cached records are reused and missing categories are constructed. Learned QA uses a fixed category vocabulary (Section~\ref{sec:latent}). The \module{Lifter}
associates their image masks with the shared geometry, and the \module{Refiner}
splits, verifies, and merges the resulting candidates into object instances.
Explicit spatial programs query the resulting memory, while latent injection
encodes its structured object attributes and pooled appearance features.

\subsection{Lifter: From Observations to 3D Candidates}
\label{sec:method:depth}
DA3 predicts depth, confidence, camera intrinsics, and poses from the RGB
frames~\citep{da3}, using its metric branch for scale without measured
depth, scanned geometry, or reference trajectories. After aligning
reconstruction chunks, we fuse reliable observations into voxel occupancy
$\vox$ and preserve frame--pixel--voxel associations $\mathcal A$,
linking the fused geometry back to its image evidence.
For each requested category $c$, SAM3 supplies masks independently in each
frame~\citep{sam3}. A frame may contain multiple masks for the same category;
their frame-local IDs do not establish identities across views.
The associations $\mathcal A$ map each mask to its voxel support.
A voxel is assigned to $c$ when target votes outnumber non-target votes
among its tracked observations. Spatial connectivity groups these voxels
into initial 3D candidates. Appendix~\ref{app:impl} provides reconstruction,
association, and sampling details.

\subsection{Refiner: Resolving Object Identity}
\label{sec:method:instance}
The initial candidates may join neighboring objects or cover only part of an object.
\module{Split} uses cross-view mask support to separate candidates for category checking by \module{Verify}; \module{VLM Merge} then consolidates surviving fragments of the same object.
The order allows category decisions to act on separated candidates before duplicate identities are combined.

\paragraph{Mask-support graph splitting (\module{Split}).}
Two adjacent chairs may become connected in 3D while remaining separable
in image masks. \module{Split} therefore groups mask observations by shared 3D
support rather than treating geometric connectivity as object identity.
Within each candidate $G$, a node $n=(t,j)$ represents mask $j$ in frame
$t$, with voxel support $S_n\subseteq G$ retrieved through $\mathcal A$.
Their agreement is measured by
\begin{equation}
    w(n,n') =
    \frac{|S_n \cap S_{n'}|}
         {\min\bigl(|S_n|,|S_{n'}|\bigr)}.
    \label{eq:split-graph}
\end{equation}
Normalizing by the smaller support allows a partial observation to agree
strongly with a more complete one. Nodes are connected when
$|S_n\cap S_{n'}|\geq m_{\cap}$ and $w(n,n')\geq\tau_w$.
Graph components define sub-instance candidates, and cross-frame voting
assigns voxels to them. Geometrically connected regions can therefore be separated when their mask observations form distinct connected components in the support graph. Graph settings and connectivity conditions are given in
Appendices~\ref{app:impl-audit:construction} and~\ref{app:graph-boundary}.

\paragraph{Construction-time visual verification (\module{Verify}).}
Before category checking, early symbolic merging joins adjacent fragments from different initial components when their shared views show strong same-mask agreement.
Common geometric cleanup removes duplicate support, small components, and noise slivers (Appendix~\ref{app:impl-audit:construction}).

For each prepared candidate, retained associations identify the
most-overlapping mask in each frame. We select at most three representative views using candidate support, mask confidence, and viewpoint diversity, and provide the VLM with original and candidate-highlighted images. The VLM judges whether the highlighted
candidate represents the intended coarse category. An explicit \emph{No}
removes the entire 3D candidate. Thus, the candidate partition determines the geometric unit retained or discarded by verification.

\paragraph{Post-verification identity merging (\module{VLM Merge}).}
\label{sec:method:merge}
Category-valid candidates may still depict the same object. Whereas \module{Split}
links mask observations by voxel overlap, \module{VLM Merge} checks whether distinct
candidates associate with the same image mask, even when their voxel
supports do not overlap. Unlike the early merge, this stage is not
restricted by adjacency or initial-component origin.
For a pair $(a,b)$, shared-mask agreement is
$\operatorname{agree}(a,b)=
N_{ab}^{\mathrm{same}}/N_{ab}^{\mathrm{candidate}}$,
where the denominator counts frames with valid mask associations for both candidates, and the numerator counts the subset in which both candidates are associated with the same mask.
We accept a merge at agreement $\geq0.8$ and reject it at agreement $\leq0.2$.
For intermediate or unavailable agreement, a VLM uses at most three diverse views to judge whether the candidates represent the same object. Union--find consolidates accepted pairs
and unions their existing voxel support without adding new observations.
\module{VLM Merge} and view-selection settings are detailed in
Appendix~\ref{app:impl-audit:construction}.

\paragraph{Resulting scene memory.}
The scene memory contains the shared geometry and object records for all categories processed so far:
\begin{equation}
    \mem =
    \bigl(
        \vox,
        \mathcal A,
        \{(i,c_i,G_i)\}_{i=1}^{N},
        \mathcal S
    \bigr),
    \label{eq:memory}
\end{equation}
where each instance has an ID $i$, category $c_i$, and observed voxel
support $G_i$. The scene table
$\mathcal S=
\{(i,c_i,\mathbf p_i,\mathbf s_i,\mathbf r_i)\}_{i=1}^{N}$
summarizes its center, axis-aligned size, and observation support
(Appendix~\ref{app:memory-fields}). The table and voxel records share
instance IDs, providing compact summaries and detailed geometric support
for the same stored objects.
Explicit spatial programs access these records through the interfaces in Section~\ref{sec:geometric:program}.
For learned readout, each object record also includes an appearance descriptor pooled from RGB observations, which is encoded jointly with its structured attributes (Section~\ref{sec:latent}).

\subsection{Explicit Spatial Programs}
\label{sec:method:table}
\label{sec:geometric}
\label{sec:geometric:program}
A frozen Qwen3-VL-32B~\citep{qwen3vl} planner translates each question into a Python
program, executed in a restricted sandbox with read-only spatial
operations. The planner interprets object descriptions and relations;
the executor resolves the corresponding candidates and computes quantities
from stored identities, geometry, and linked views without modifying
persistent memory.

\label{sec:geometric:geometry}
\label{sec:geometric:operations}
Counting enumerates stored instances
$\mathcal I_c = \{i : c_i = c\}$. For finer descriptions, query-time \module{Fine Verify} uses the linked views to screen candidate instances. Only candidates receiving an explicit \emph{No} are excluded from the current count; stored instances remain unchanged. Distance queries read selected support sets $P_A,P_B$ and
compute
$d(P_A,P_B) = \min_{\mathbf x \in P_A,\,\mathbf y \in P_B}
\norm{\mathbf x-\mathbf y}_2$,
the minimum distance between observed supports. Relative distance ranks references by this quantity; direction and landmark-sequence queries use support centroids in the question's reference frame.
Object size uses geometric extents, and room area uses the scene footprint.
Task-specific rules resolve ambiguous references using bound instances or category support (Appendix~\ref{app:impl-audit:queries}).

\subsection{Latent Injection}
\label{sec:latent}
For learned QA, we construct records over 14 coarse categories.
An object encoder combines each record's category, center, size, and observation support with pooled appearance, producing one row per object in memory matrix $\mathbf M$.
Frozen Qwen3-VL visual features from the QA frames are associated with 3D locations using predicted DA3 geometry and mean-pooled inside each instance box.
The pooled descriptor augments the structured representation through an appearance adapter; a validity mask suppresses this residual when visual support is unavailable.
Appendix~\ref{app:latent:encoding} specifies the encoder and missing-category placeholders.

The frozen VLM receives video frames and the question, including a situation description when provided, and reads the memory after each decoder layer through gated cross-attention~\citep{flamingo}:
\begin{equation}
    \widetilde{\mathbf H}^{(\ell)}
    =\mathbf H^{(\ell)}+\tanh(g)\,
    \operatorname{CrossAttn}\!\left(\mathbf H^{(\ell)},\mathbf M\right).
    \label{eq:readout}
\end{equation}
Decoder states supply queries and memory vectors supply keys and values. The attention projections and gate are shared across decoder layers.
We train only the object encoder, appearance adapter, and shared readout.
Training tables perturb ground-truth (GT) boxes to model missed and spurious instances and geometric errors, using statistics calibrated on training scenes.
Alongside answer supervision, a margin objective encourages lower answer loss with the original memory than with a memory whose targeted categories, centers, and appearance are jointly replaced by donor values from another training scene.
Inference uses predicted video memory. Appendix~\ref{app:latent} details the perturbations and objective.

\section{Experiments}
\label{sec:experiments}

We evaluate spatial reasoning on \revsi{}, then use construction comparisons to examine the role of object identity in counting and geometric queries. SQA3D and ScanQA evaluate a learned interface to the object memory.

\edef\SpatialMemSavedDblTopNumber{\number\value{dbltopnumber}}
\setcounter{dbltopnumber}{1}
\begin{table*}[t]
 \centering

 \renewcommand{\arraystretch}{1.04}
 \setlength{\aboverulesep}{0.35ex}
 \setlength{\belowrulesep}{0.5ex}
 \caption{\revsi{} results (\%; numerical tasks: MRA, otherwise accuracy).
 Bold indicates \ours{} scores that are the highest in their respective columns.
 $^{\mathrm{T}}$: ReVSI-Tiny results (1,093 questions)~\citep{revsi}; $\dagger$: default-setting reevaluation; $\ddagger$: five-task mean; $*$: recomputed seven-task mean; --: unreported.}
 \label{tab:revsi_main_s4}
 \label{tab:revsi}
 \small
 \setlength{\tabcolsep}{2.5pt}
 \begin{tabularx}{\linewidth}{@{}Ylrrrrrrrr@{}}
 \toprule
 Method & Frames & Cnt & Dist & Size & Room & R.Dist & R.Dir & Route & Avg\\
 \midrule
 \multicolumn{10}{@{}l}{\emph{Frequency baseline}}\\
 Chance~\citep{revsi} & ALL &52.2&40.1&17.4&20.9&25.8&31.9&30.2&31.2$^*$\\
 \midrule
 \multicolumn{10}{@{}l}{\emph{Proprietary models}}\\
 GPT-5.2$^{\mathrm{T}}$~\citep{gpt52} &64&56.2&41.5&73.9&63.0&48.4&34.9&38.2&50.9\\
 Gemini 3 Flash$^{\mathrm{T}}$~\citep{gemini3flash} &1 FPS&65.7&53.1&77.6&52.8&64.6&47.9&41.8&57.6\\
 Gemini 3 Pro$^{\mathrm{T}}$~\citep{gemini3pro} &1 FPS&60.1&54.7&79.3&51.9&68.1&56.0&56.4&60.9\\
 \midrule
 \multicolumn{10}{@{}l}{\emph{Open-source, zero-shot}}\\
 Qwen3-VL-8B~\citep{qwen3vl} &64&40.4&52.3&69.0&45.1&57.1&39.5&40.5&49.1\\
 Qwen3-VL-32B &64&48.5&67.8&72.9&52.1&55.5&38.4&47.0&54.6\\
 Qwen3-VL-32B &128&48.8&68.8&74.0&49.1&56.7&38.5&47.9&54.8\\
 InternVL3.5-8B~\citep{internvl35} &64&43.3&54.6&64.2&47.6&45.0&36.3&44.4&47.9\\
 InternVL3.5-38B~\citep{internvl35} &64&43.8&60.6&70.2&58.4&57.4&45.9&42.7&54.1\\
 LLaVA-Video-72B~\citep{llavavideo} &64&40.1&29.6&59.3&27.9&39.6&24.8&43.0&37.8\\
 \midrule
 \multicolumn{10}{@{}l}{\emph{Specialized, trained on VSI-style data}}\\
 Cambrian-S-7B~\citep{cambrians} &128&48.4&60.5&65.5&46.7&37.1&48.5&37.0&49.1\\
 VST-7B-SFT~\citep{vst} &4 FPS&35.4&52.6&67.9&47.2&49.2&36.9&35.4&46.4\\
 VLM-3R-7B~\citep{vlm3r} &32&41.6&61.6&64.8&52.5&46.5&49.5&34.1&50.1\\
 Spatial-MLLM-4B (820k)~\citep{spatialmllm} &16&41.5&40.0&53.1&--&30.7&39.2&--&40.9$^\ddagger$\\
 SpaceR-7B~\citep{spacer} &32&30.7&34.5&52.0&18.6&22.8&34.5&20.2&30.5\\
 SpatioLM-8B$^\dagger$~\citep{spatiolm} &32&47.4&64.0&68.8&57.4&44.6&51.8&57.4&55.9\\
 \midrule
 \multicolumn{10}{@{}l}{\emph{Agentic, per-question tool use}}\\
 S-Agent (GPT-5.4)~\citep{sagent} &64&54.0&45.6&62.6&53.4&63.6&66.4&66.1&58.8\\
 \midrule
 \multicolumn{10}{@{}l}{\emph{Ours: object-level memory}}\\
 \ours{} (Qwen3-VL-32B) &64&\textbf{70.4}&67.8&66.7&64.1&64.9&57.5&35.7&61.0\\
 \ours{} (Qwen3-VL-32B) &128&69.1&70.3&67.6&\textbf{67.5}&67.7&58.5&36.7&62.5\\
 \ours{} (Qwen3-VL-32B) &$\leq$300&70.1&\textbf{71.3}&68.1&67.3&\textbf{69.4}&62.1&48.9&\textbf{65.3}\\
 \bottomrule
 \end{tabularx}
\end{table*}

\begin{figure*}[t]
 \centering
 \includegraphics[width=0.90\linewidth]{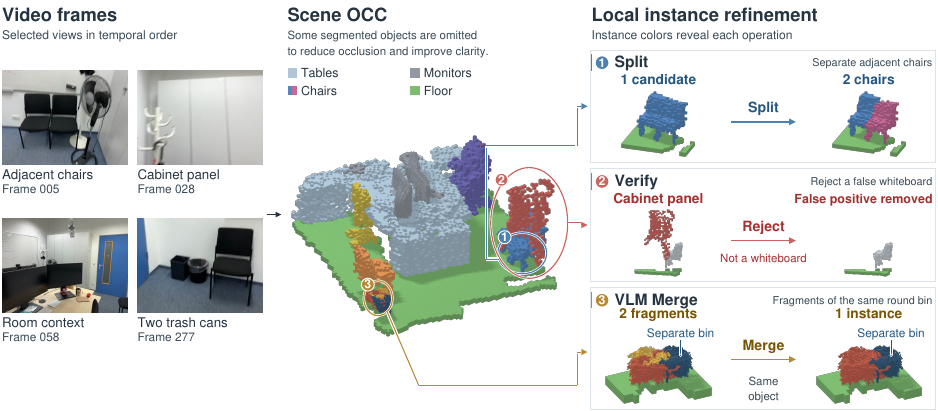}

 \caption{\textbf{Object identity refinement within one scene.}
 Sampled RGB frames (left) provide context; scene occupancy (center) marks the locations of the three refinement examples (right).
 (1) \module{Split} separates one connected candidate into two adjacent chairs.
 (2) \module{Verify} removes a cabinet panel misclassified as a whiteboard.
 (3) \module{VLM Merge} consolidates two fragments of one round bin into a single instance while retaining the neighboring bin.
 Colors in the local views distinguish instance identities.}
 \label{fig:identity_refinement_s4}
 \label{fig:qualitative}
\end{figure*}

\begin{table}[!t]
    \centering
    \small
    \setlength{\tabcolsep}{1.5pt}
    \renewcommand{\arraystretch}{1.12}

    \caption{Identity-repair comparisons on \revsi{} (\%).
 \module{S}/\module{V}/\module{M}: \module{Split}/\module{Verify}/\module{VLM Merge} in Figure~\ref{fig:construction-pipeline}.
 \module{V} includes early symbolic merging and the VLM category check; $\checkmark$/--: on/off.
 Count/Dist.: MRA; Dir.: accuracy.
 Protocol: Appendix~\ref{app:identity-ablation}.}
    \label{tab:revsi_ablation_s4}
    \label{tab:identity-ablation}
    \begin{tabular*}{\linewidth}{@{\extracolsep{\fill}}lcccrrr@{}}
    \toprule
    Config. & \module{S} & \module{V} & \module{M} & Count & Abs. dist. & Rel. dir.\\
    \midrule
    \textbf{(a) Full pipeline} & $\checkmark$ & $\checkmark$ & $\checkmark$ & \textbf{70.1} & \textbf{71.3} & \textbf{62.1}\\
    (b) \module{V+M} & -- & $\checkmark$ & $\checkmark$ & 48.9 & 61.1 & 46.3\\
    (c) \module{S+V} & $\checkmark$ & $\checkmark$ & -- & 55.6 & 68.3 & 58.2\\
    (d) \module{S} only & $\checkmark$ & -- & -- & 46.2 & 65.1 & 53.9\\
    (e) Baseline & -- & -- & -- & 49.2 & 64.8 & 53.9\\
    \bottomrule
    \end{tabular*}
\end{table}

\subsection{Experimental setup}

\paragraph{Benchmarks and metrics.}
\revsi{}~\citep{revsi} revises VSI-Bench~\citep{vsibench} with
video-verified annotations for evaluating object counting, geometric
measurement, and spatial relations.
The primary comparison uses its \textnormal{all\_frame} evaluation subset, comprising 6,808 questions
across 380 scenes and seven spatial tasks, while constructing memory from
at most 300 sampled RGB frames per video.
We report mean relative accuracy (MRA) for numerical tasks and accuracy
for multiple-choice tasks, following official task-macro aggregation with
failed answers assigned zero credit (Appendix~\ref{app:metrics}).
For situated question answering on \sqa{}~\citep{sqa3d}, we report exact
match (EM) and refined exact match (ER1) on 3,519 test questions.
For scene-level question answering on \scanqa{}~\citep{scanqa}, we report
generative multi-reference EM and CIDEr~\citep{cider} on 4,675 validation questions.

\paragraph{Implementation and baselines.}
Memory construction uses DA3 geometry, SAM3 masks, and Qwen3-VL-32B visual verification.
On \revsi{}, DA3 reconstruction and SAM3 segmentation use up to 300 sampled RGB frames per video. Visual verification reads selected supporting views from this observation pool.
A frozen Qwen3-VL-32B planner generates the explicit queries.
Table~\ref{tab:revsi_main_s4} lists observation budgets. We evaluate Qwen3-VL-32B at 64 and 128 frames and SpatioLM with its default 32-frame input; other external results retain their source evaluation protocols~\citep{revsi,sagent}.
Latent injection uses frozen Qwen3-VL-8B~\citep{qwen3vl} with a trainable object encoder, appearance adapter, and shared readout. The QA branch and appearance pooling share 32 RGB frames, while memory construction uses up to 300 frames.
Appendices~\ref{app:impl} and~\ref{app:latent} provide implementation details.

\subsection{Main results on \revsi{}}
\label{sec:exp:revsi}
\label{sec:exp:revsi:setup}
\label{sec:exp:revsi:main}
\label{sec:exp:revsi:ablation}

\paragraph{Performance at matched frame budgets.}
On the same 6,808-question \textnormal{all\_frame} set, \ours{} exceeds Qwen3-VL-32B by 6.4 and 7.7 percentage points in seven-task average at matched budgets of 64 and 128 RGB frames, respectively (Table~\ref{tab:revsi_main_s4}).
The largest gains occur in counting and relative direction, tasks that require distinguishing instances and locating spatial references.
Increasing the budget from 64 to 128 frames improves \ours{} by 1.5 points, compared with 0.2 for Qwen3-VL-32B.

\paragraph{Comparison across operating configurations.}
With up to 300 frames, \ours{} reaches a seven-task average of 65.3\% on this evaluation set.
Across the listed budgets, \ours{} leads in counting, absolute distance, relative distance, and room area.

\paragraph{Identity refinement improves spatial queries.}
Table~\ref{tab:revsi_ablation_s4} varies memory construction while holding query programs fixed.
All configurations retain common geometric processing; \module{V} comprises early symbolic merging and the VLM category check.
The complete pipeline improves counting, absolute distance, and relative direction by 20.9, 6.5, and 8.2 percentage points over the candidate baseline.
Appendix~\ref{app:identity-ablation} details the protocol and error statistics; Figure~\ref{fig:identity_refinement_s4} illustrates the refinement decisions.

\paragraph{Splitting supplies distinct candidates.}
Table~\ref{tab:revsi_ablation_s4} shows that adding \module{Split} to \module{Verify}+\module{VLM Merge} raises counting MRA from 48.9\% to 70.1\%.
On its own, \module{Split} shifts counting errors from underestimation toward overestimation (Appendix~\ref{app:identity-ablation}): separating connected support produces finer candidates that still need validation and consolidation.
As shown in Figure~\ref{fig:identity_refinement_s4}(1), \module{Split} separates two adjacent chairs initially grouped as one connected candidate, allowing their instances to be judged independently.

\paragraph{Verification filters invalid candidates.}
In Table~\ref{tab:revsi_ablation_s4}, adding the complete \module{Verify} stage after \module{Split} raises counting MRA from 46.2\% to 55.6\%, alongside gains in distance and direction.
Appendix~\ref{app:identity-ablation} isolates the VLM category check from early merging and finds gains in all three tasks.
The candidate partition matters: without \module{Split}, additional missing distance and direction references are traced to category checks rejecting every candidate in 69 scene--category pairs.
Verification removes whole candidates, so its input partition affects which geometry remains available for queries.
Figure~\ref{fig:identity_refinement_s4}(2) illustrates a category correction: rejecting a cabinet panel misclassified as a whiteboard removes an unrelated surface from counting and spatial-reference selection.

\paragraph{Consolidation resolves fragmented identities.}
Adding \module{VLM Merge} after \module{Split}+\module{Verify} in Table~\ref{tab:revsi_ablation_s4} raises counting and absolute-distance MRA by 14.5 and 3.0 points, respectively.
Overcounted answers decrease from 458 to 248, although undercounts increase (Appendix~\ref{app:identity-ablation}), consistent with consolidation addressing duplicate identities among category-valid candidates.
Figure~\ref{fig:identity_refinement_s4}(3) shows the intended distinction: two fragments of one bin become one instance, while the neighboring bin remains separate.
The resulting record associates the retained fragments with one object for counting and geometric access.

\paragraph{Scene-memory construction results.}
Figure~\ref{fig:scene-memory-results} compares our memory with RGB observations and ground truth for five scenes. Additional examples appear in Appendix~\ref{app:scene-memory-results}.

\begin{figure}[t]
  \centering
  \includegraphics[width=\linewidth]{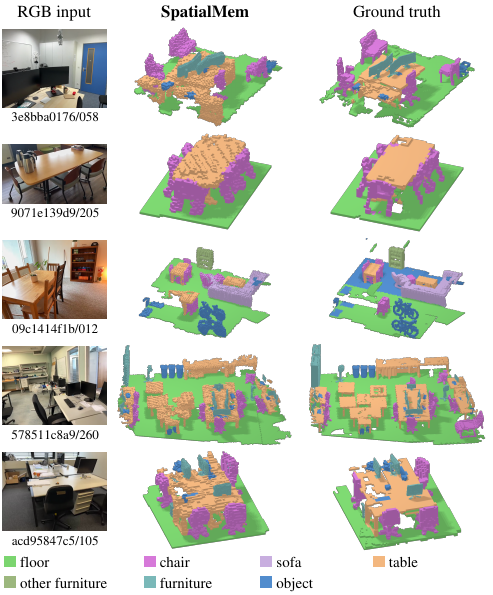}
  \caption{\textbf{Scene-memory results.} Rows show five scenes; columns show RGB, our memory, and ground truth. Geometry views share semantic colors.}
  \label{fig:scene-memory-results}
\end{figure}

\begin{table*}[t]
  \centering

  \caption{\textbf{Spatial QA on \scanqa{} validation and \sqa{} test.}
  EM, ER1, and EM-1 are percentages. QA frames count VLM video inputs; \ours{} constructs memory from up to 300 RGB frames and pools appearance from its 32 QA frames. Bold indicates the best reported result within each multi-method input group.}
  \label{tab:spatial_qa_s4}
  \label{tab:sqa}
  \label{tab:qa:external}
  \small
  \setlength{\tabcolsep}{5pt}
  \renewcommand{\arraystretch}{0.97}
  \setlength{\aboverulesep}{0.35ex}
  \setlength{\belowrulesep}{0.5ex}
  \begin{tabularx}{\linewidth}{@{}lYc*{4}{>{\raggedleft\arraybackslash}p{0.065\textwidth}}@{}}
    \toprule
    Method & Input & QA frames
      & \multicolumn{2}{c}{\scanqa{}}
      & \multicolumn{2}{c}{\sqa{}}\\
    \cmidrule(lr){4-5}\cmidrule(lr){6-7}
    & & & EM-1 & CIDEr & EM & ER1\\
    \midrule

    Blind (official)~\citep{sqa3d}
      & Text & 0 & -- & -- & 43.7 & --\\

    \midrule
    \multicolumn{7}{@{}l}{\emph{Depth/pose- or reconstruction-assisted methods}}\\

    LLaVA-3D~\citep{llava3d}
      & RGB + depth + camera intrinsics and poses & 32 & 30.6 & 103.1 & 60.1 & --\\

    Video-3D-LLM~\citep{video3dllm}
      & RGB + depth + camera intrinsics and poses & 32 & 30.1 & 102.1 & 58.6 & --\\

    Ross3D~\citep{ross3d}
      & RGB + depth + camera intrinsics and poses & 32 & 30.8 & \textbf{107.0} & 63.0 & 65.7\\

    SpatialPrompting~\citep{spatialprompting}
      & RGB + depth + camera intrinsics and poses$^{a}$ & 30 & 27.3 & 88.6 & 52.7 & --\\

    \begin{tabular}[c]{@{}l@{}}GPT4Scene\\(Qwen2.5-VL-7B)~\citep{gpt4scene}\end{tabular}
      & RGB + reconstructed BEV$^{b}$ & 32 & \textbf{31.2} & 105.7 & \textbf{63.5} & \textbf{66.2}\\

    \midrule
    \multicolumn{7}{@{}l}{\emph{RGB-video-based methods}}\\

    Spatial-MLLM-4B~\citep{spatialmllm}
      & RGB & 16$^{c}$ & 26.3 & 91.8 & 55.9 & 58.7\\

    SpatioLM-8B~\citep{spatiolm}
      & RGB & 48 & -- & 101.8 & 56.5 & 58.6\\

    Loc3R-VLM~\citep{loc3r}
      & RGB & 32 & 28.2 & 100.4 & \textbf{62.8} & \textbf{65.0}\\

    3D-IDE~\citep{3dide}
      & RGB & 32 & 29.8 & 102.1 & 59.2 & --\\

    \midrule

    Qwen3-VL-8B$^\dagger$~\citep{qwen3vl}
      & RGB & 32 & 28.7 & 83.4 & 53.2 & 56.6\\

    \ours{}
      & RGB & 32$^{d}$ & \textbf{31.0} & \textbf{103.0} & 58.6 & 61.7\\

    \bottomrule
  \end{tabularx}

  \par\vspace{3pt}
  \begin{minipage}{\linewidth}
    \footnotesize\raggedright
    \textit{Notes:} Camera intrinsics and poses refer to the scanning camera.
    $^\dagger$: our baseline evaluations; --: unavailable for the listed configuration.
    $^{a}$~SpatialPrompting selects keyframes using depth;
    GPT-4o receives RGB keyframes and camera-pose text.
    $^{b}$~GPT4Scene derives its BEV from ScanNet reconstruction
    and uses camera parameters in preprocessing.
    $^{c}$~Spatial-MLLM processes 128 candidate frames and selects 16.
    Video-3D-LLM and 3D-IDE sample uniformly.
    \par
    $^{d}$~\ours{} shares the 32 QA frames with appearance pooling; training and inference protocols are detailed in Section~\ref{sec:latent:comparison} and Appendix~\ref{app:latent}.
  \end{minipage}
\end{table*}

\subsection{Spatial question answering on SQA3D and ScanQA}
\label{sec:latent:comparison}
\paragraph{Evaluation protocol.}
We compare the trained interface with the memory-free Qwen3-VL-8B backbone, keeping the backbone frozen and using the same 32 QA frames, prompts, and answer constraints.
\ours{} constructs memory from 300 frames per \sqa{} scene and 295--300 per \scanqa{} scene; appearance pooling uses the 32 QA frames.
The interface is trained with 24 QA frames, answer supervision, and perturbed training-scene GT boxes, and evaluated with predicted video memory (Appendix~\ref{app:latent}).

\paragraph{Learned readout improves QA accuracy.}
\ours{} raises EM from 53.2\% to 58.6\% on \sqa{} and from 28.7\% to 31.0\% on \scanqa{}, improving over the memory-free backbone by 5.4 and 2.3 percentage points.
The corresponding \sqa{} ER1 and \scanqa{} CIDEr scores reach 61.7\% and 103.0.
We next test memory content at fixed weights.

\begingroup
\setlength{\intextsep}{4pt}
\begin{table}[H]
    \centering
    \small
    \setlength{\tabcolsep}{2.5pt}
    \renewcommand{\arraystretch}{1.0}

    \caption{\textbf{Object-memory and direct-video interventions (EM, \%).}
    Memory rows share the trained model from Table~\ref{tab:sqa}; ``No memory'' uses the backbone without the trained readout.
    RGB/Black changes VLM frames while preserving memory, including appearance. Table replacements jointly modify structured and appearance fields (Appendix~\ref{app:diag:main}).}

    \label{tab:scene_input_interventions}
    \label{tab:diag}
    \begin{tabularx}{\linewidth}{@{}Yrrrr@{}}
        \toprule
        & \multicolumn{2}{c}{ScanQA}
        & \multicolumn{2}{c}{SQA3D} \\
        \cmidrule(lr){2-3}\cmidrule(l){4-5}
        Input table & RGB & Black & RGB & Black \\
        \midrule
        \textbf{Scene table} & \textbf{31.0} & \textbf{18.8} & \textbf{58.6} & \textbf{43.9} \\
        \midrule
        No memory (direct) & 28.7 & 15.6 & 53.2 & 36.8 \\
        Constant table & 23.4 & 13.7 & 38.6 & 26.6 \\
        Incorrect table (1 category) & 23.5 & 13.8 & 36.3 & 24.3 \\
        Fixed 2 categories & 24.9 & 14.3 & 48.3 & 38.4 \\
        Fixed 5 categories & 25.8 & 14.4 & 48.7 & 38.7 \\
        \bottomrule
    \end{tabularx}
\end{table}
\endgroup

\paragraph{Scene-specific object records support the readout.}
With weights and row counts fixed, scene memory outperforms every constant or fixed-category replacement in Table~\ref{tab:diag}.
With RGB input, its gains over the constant table are 20.0 points on \sqa{} and 7.6 on \scanqa{}, supporting the readout's dependence on scene-specific records.
The replacements jointly change structured attributes and appearance, so they test the combined object representation.

\paragraph{Direct frames complement object memory.}
Black VLM frames preserve the original memory, including its appearance features.
Restoring direct RGB input raises EM from 43.9\% to 58.6\% on \sqa{} and from 18.8\% to 31.0\% on \scanqa{}.
Thus, direct views provide useful evidence beyond the structured attributes and pooled appearance retained in the object records.

\FloatBarrier
\section{Conclusion}
\label{sec:conclusion}
\ours{} turns monocular video into reusable spatial knowledge for VLMs.
Cross-view identity refinement organizes geometric and visual evidence into object records, helping VLMs understand which objects are present, where they are, and how they relate to one another.
Evaluations on \revsi{}, \sqa{}, and \scanqa{} demonstrate gains in spatial reasoning and QA, while construction ablations show that identity refinement makes the memory more effective for counting and geometric queries.
Input interventions further show that scene-specific memory and direct RGB views provide complementary evidence for learned question answering.
These results point toward a broader vision of spatial intelligence: VLMs that build persistent knowledge of the environments they observe and use that knowledge to reason across questions and tasks.

\clearpage
\setcounter{dbltopnumber}{\SpatialMemSavedDblTopNumber}
\raggedbottom
\clearpage
\end{cbunit}
\begin{cbunit}
\flushbottom
\appendix
\setcounter{page}{1}
\renewcommand{\thepage}{S\arabic{page}}
\hypersetup{pageanchor=true}
\maketitlesupplementary
\phantomsection
\addcontentsline{toc}{section}{Supplementary Material}
\label{cvpr:supplement-start}
The supplementary material provides construction and query details (Appendix~\ref{app:impl}), the latent-injection architecture and training protocol (Appendix~\ref{app:latent}), and additional scene-input diagnostics (Appendix~\ref{app:ablation}).

\section{Implementation Details and Execution Semantics}
\label{app:impl}
\subsection{Reconstruction and Scene-Table Fields}
\label{app:memory-fields}
\paragraph{Back-projection and coordinate frame.}
Depth Anything 3 (DA3) estimates depth maps $\mathbf{D}_t$, confidence maps $\mathbf{C}_t$, camera intrinsics $\mathbf{K}_t$, and poses.
For frame $t$ in chunk $k$, let $(\mathbf{R}_t^{\mathrm{loc}},\mathbf{t}_t^{\mathrm{loc}})$ be its local camera-to-world pose and $(s_k,\mathbf{R}_k,\mathbf{t}_k)$ the similarity transform from the chunk to the global reconstruction frame.
For pixel depth $d_t(u,v)=(\mathbf{D}_t)_{u,v}$, back-projection gives
\begin{equation}
\begin{aligned}
\mathbf{x}_t(u,v)
 &=s_k\mathbf{R}_k\!\bigl(
 \mathbf{R}_t^{\mathrm{loc}}d_t(u,v)\mathbf{K}_t^{-1}[u,v,1]^\top\\
 &\qquad +\mathbf{t}_t^{\mathrm{loc}}\bigr)+\mathbf{t}_k.
\end{aligned}
\label{eq:backproj}
\end{equation}
Low-confidence observations are filtered before voxel fusion, which retains the frame--pixel--voxel associations used by identity repair.
Position and direction queries on \revsi{} operate in the reconstruction frame, with the horizontal plane estimated from geometry.
Table~\ref{tab:impl-audit:construction} records model, alignment, confidence, resolution, and storage settings.

\paragraph{Scene-table summaries.}
For each instance $i$ with voxel support $G_i$ and voxel centers $\mathbf x_v$, we compute the center and axis-aligned size as
\begin{equation}
\begin{aligned}
 \mathbf p_i&=\frac{1}{|G_i|}\sum_{v\in G_i}\mathbf x_v,\\
 \mathbf s_i&=\max_{v\in G_i}\mathbf x_v-\min_{v\in G_i}\mathbf x_v.
\end{aligned}
\end{equation}
The observation-support feature vector is
\begin{equation}
 \mathbf r_i=\bigl(n_i^{\mathrm{obs}},|G_i|,\bar C_i,
 \ind{n_i^{\mathrm{obs}}>0}\bigr),
\label{eq:reliability}
\end{equation}
where $n_i^{\mathrm{obs}}$ is the number of distinct supporting frames and $\bar C_i$ is the mean depth confidence.
The remaining fields record voxel count and observation-record availability.

\subsection{Construction and Identity Repair}
Figure~\ref{fig:construction-pipeline} summarizes perception, instance processing, and memory storage.
The geometric and semantic streams share observation frames and exchange evidence through frame--pixel--voxel associations.
The preparation phase of \module{Verify} applies early symbolic merging and geometric cleanup before the VLM category check.
Early merging requires candidates to come from different initial components and to have sufficiently close bounding boxes. Post-verification \module{VLM Merge} considers candidates retained by the category filter without either restriction.

\subsection{Construction Settings and Memory Reuse}
\label{app:impl-audit:construction}

\begin{table*}[t]
\centering
\small
\setlength{\tabcolsep}{4pt}
\renewcommand{\arraystretch}{1.0}
\caption{Construction settings for the shared 5\,cm + 1\,cm mixed-resolution memory used by counting and object-geometry queries. Observation counts denote frame--pixel records, not distinct frames.}
\label{tab:impl-audit:construction}
\begin{tabularx}{\linewidth}{@{}P{0.18\linewidth}Y@{}}
\toprule
Stage & Settings and execution rules\\
\midrule
Frames and resolution & Full-video dynamic sampling, up to 300 frames. RGB width: 1280; heights: 960, 1707, or 2276. Depth-processing resolution parameter: 756.\\
DA3 and point clouds~\citep{da3} & Metric DA3NESTED-GIANT-LARGE-1.1; 80-frame chunks, 40-frame overlap, dense Sim(3) alignment, no loop closure. Retain confidence $\ge0.5\bar c$ and $>10^{-5}$ ($\bar c$: scene mean), then randomly keep 25.0\% of valid points per frame.\\
SAM3~\citep{sam3} & Per-frame text segmentation in image mode; no video tracking; cache score threshold: 0.35.\\
Voxels and candidates & Initial Chebyshev connectivity radius: 10 cells; minimum component: 20 voxels. Framework length/volume thresholds scale with resolution; internal split-support counts do not scale uniformly.\\
Category votes and nodes & Target votes $>$ non-target votes. Per frame: component support $\ge50$ observations; mask support $\ge30$ and share $\ge0.05$. After two erosions: $\ge30$ observations and $\ge5$ distinct voxels.\\
Graph and assignment & Edges: intersection $\ge20$ voxels and overlap coefficient $\ge0.5$. Assignment: leading vote share $\ge0.60$, 26-neighborhood attachment for unresolved voxels, two mode-smoothing passes. Group remerging requires support overlap $\ge0.30$ and at most two co-visible frames.\\
Early symbolic merge & Before category checking: different initial components, bbox gap $\le2$ cells per axis. Valid shared frames require $\ge20$ observations and dominant-mask share $\ge0.5$ per fragment. For $r=n_{\rm same}/(n_{\rm same}+n_{\rm diff})$, merge at $r\ge0.8$; reject at $r\le0.2$ with $n_{\rm diff}\ge5$; otherwise keep separate. No additional minimum shared-frame count.\\
Geometric cleanup & Deduplicate if one-cell dilation of the larger fragment covers $\ge0.60$ of the smaller. Relative voxel-count threshold: 0.08, with category-specific exemptions. Delete slivers only when gap $>0.10$\,m, thin dimension $\le0.10$\,m, count $\le30$ voxels, and count $<5.0\%$ of the largest component.\\
\module{Verify}: category check & Qwen3-VL-32B-Instruct~\citep{qwen3vl}; $\le3$ original/highlighted view pairs. Per-frame mask: maximum candidate overlap. View score: candidate support $\times$ SAM3 confidence; prefer optical-axis separation $\ge45^\circ$, then fill by rank. Explicit \emph{No} removes the whole candidate.\\
Post-verification \module{VLM Merge} & Same-mask agreement: merge at $\ge0.8$; reject at $\le0.2$; otherwise or when unavailable, use the VLM (Section~\ref{sec:method:merge}). Up to three views, ranked by smaller candidate support, then total support; prefer optical-axis separation $\ge45^\circ$, without filling unused slots. Union--find unions identities and existing support. No initial-component or bbox-gap restrictions.\\
Stored observations & Top four confidence-ranked records per physical voxel (frame, pixel, confidence). This storage cap does not limit observations used by \module{Split}.\\
\bottomrule
\end{tabularx}
\end{table*}

\begin{table*}[t]
\centering
\small
\setlength{\tabcolsep}{2pt}
\renewcommand{\arraystretch}{1.07}
\caption{\revsi{} results by official question subtype on the 6,808-question \textnormal{all\_frame} set (\%). Qwen denotes direct Qwen3-VL-32B answering; \ours{} uses the same backbone. The 64- and 128-frame columns compare matched RGB budgets; the final column uses up to 300 frames for memory construction. Numerical tasks use MRA; multiple-choice tasks use exact-match accuracy (EM). The seven-task average uses the official equal-weight aggregation in Eq.~\eqref{eq:revsi-aggregation}. Reported averages may differ slightly from values recomputed using the rounded subtype scores.}
\label{tab:revsi-subtypes}
\begin{tabular*}{\linewidth}{@{\extracolsep{\fill}}llrcrrrrr@{}}
\toprule
 & & & & \multicolumn{2}{c}{64 frames} & \multicolumn{2}{c}{128 frames} & $\leq$300 frames\\
\cmidrule(lr){5-6}\cmidrule(lr){7-8}\cmidrule(l){9-9}
Task & Official \textnormal{question\_type} & $N$ & Metric & Qwen & \ours{} & Qwen & \ours{} & \ours{}\\
\midrule
Object counting & \textnormal{object\_counting\_single} & 695 & MRA & 64.88 & 68.47 & 65.91 & 67.70 & 69.91\\
 & \textnormal{object\_counting\_multiple} & 396 & MRA & 32.15 & 72.32 & 31.67 & 70.45 & 70.33\\
\addlinespace[1pt]
Absolute distance & \textnormal{object\_abs\_distance} & 1,232 & MRA & 67.75 & 67.82 & 68.80 & 70.28 & 71.31\\
\addlinespace[1pt]
Object size & \textnormal{object\_size\_estimation} & 1,134 & MRA & 72.90 & 66.69 & 73.98 & 67.63 & 68.06\\
\addlinespace[1pt]
Room area & \textnormal{room\_size\_estimation\_single} & 174 & MRA & 40.23 & 66.09 & 37.18 & 69.71 & 70.57\\
 & \textnormal{room\_size\_estimation\_multiple} & 128 & MRA & 63.91 & 62.03 & 61.02 & 65.23 & 64.06\\
\addlinespace[1pt]
Relative distance & \textnormal{object\_rel\_distance\_closest} & 801 & EM & 71.79 & 63.55 & 74.78 & 65.79 & 67.79\\
 & \textnormal{object\_rel\_distance\_farthest} & 550 & EM & 39.27 & 66.18 & 38.55 & 69.64 & 70.91\\
\addlinespace[1pt]
Relative direction & \textnormal{object\_rel\_direction\_forward\_easy} & 416 & EM & 83.65 & 59.38 & 85.10 & 58.41 & 62.02\\
 & \textnormal{object\_rel\_direction\_backward\_easy} & 271 & EM & 30.63 & 56.83 & 25.83 & 58.67 & 60.15\\
 & \textnormal{object\_rel\_direction\_forward\_hard} & 371 & EM & 32.88 & 57.68 & 37.20 & 58.49 & 60.11\\
 & \textnormal{object\_rel\_direction\_backward\_hard} & 329 & EM & 6.38 & 56.23 & 5.78 & 58.36 & 66.26\\
\addlinespace[1pt]
Route planning & \textnormal{route\_planning} & 311 & EM & 46.95 & 35.69 & 47.91 & 36.66 & 48.87\\
\midrule
Seven-task average & & 6,808 & -- & 54.58 & \textbf{61.01} & 54.82 & \textbf{62.47} & \textbf{65.31}\\
\bottomrule
\end{tabular*}
\end{table*}

\paragraph{Observation inventory.}
The \revsi{} caches cover 380 scenes with 56--300 frames each; 350 have 300 frames, for 110,713 frames in total.
The SAM3 index contains 3,588 scene--category entries across 302 scenes, each covering all DA3 frames of its scene.

Table~\ref{tab:revsi-subtypes} reports the 13 official subtypes at matched 64- and 128-frame budgets and for our main up-to-300-frame configuration. Task-level comparisons are reported in Table~\ref{tab:revsi}.

\paragraph{Voxel-resolution ablation.}
Table~\ref{tab:voxel-resolution-ablation} compares the default 5\,cm + 1\,cm mixed-resolution memory with a 5\,cm configuration.
The finer representation raises counting MRA from 67.3\% to 70.1\% and the seven-task average from 65.0\% to 65.3\%.
The table reports all seven task scores and their changes.

\begin{table}[tbp]
 \centering
 \small
 \setlength{\tabcolsep}{3pt}
 \renewcommand{\arraystretch}{1.12}
 \caption{Voxel-resolution ablation on \revsi{} (\%; numerical tasks: MRA,
 otherwise accuracy). $\Delta$: 5\,cm + 1\,cm minus 5\,cm only, in
 percentage points. Scores and differences are rounded separately.}
 \label{tab:voxel-resolution-ablation}
 \begin{tabular*}{\linewidth}{@{\extracolsep{\fill}}lrrr@{}}
 \toprule
 Task & \shortstack{5\,cm\\only} & \shortstack{5\,cm\\+ 1\,cm} & $\Delta$ (pp)\\
 \midrule
 Object counting & 67.3 & \textbf{70.1} & $+2.8$\\
 Absolute distance & \textbf{71.4} & 71.3 & $-0.1$\\
 Object size & 68.0 & \textbf{68.1} & $+0.1$\\
 Room area & 67.3 & 67.3 & $0.0$\\
 Relative distance & 69.0 & \textbf{69.4} & $+0.3$\\
 Relative direction & 62.1 & 62.1 & $\approx 0.0$\\
 Route planning & \textbf{49.8} & 48.9 & $-1.0$\\
 \midrule
 Seven-task average & 65.0 & \textbf{65.3} & $+0.3$\\
 \bottomrule
 \end{tabular*}
\end{table}

\paragraph{Multiple masks and invalid associations.}
Valid mask IDs start at 0; background is encoded as $-1$.
A voxel may associate with multiple pixels, and thus multiple masks, in one frame.
For mask $m\ge0$ in frame $t$, the corresponding node has voxel support $S_{t,m}=\{v:\exists(t,u,w)\in\mathcal A(v),\ (\mathbf{M}_t)_{u,w}=m\}$, where $\mathcal A(v)$ denotes the observation records of voxel $v$ and $\mathbf{M}_t$ is the mask-label map for frame $t$.
The auxiliary early symbolic merge uses each fragment's dominant mask satisfying its share threshold.
If none is valid, the association is $\bot$ and the frame is excluded from that early merge's shared-frame set.
These dominant-mask support thresholds specify the early step, rather than the post-verification rule in Section~\ref{sec:method:merge}.

\subsection{Three-Task Ablation: Configurations and Evaluation Protocol}
\label{app:identity-ablation}
\paragraph{Stage switches and common processing.}
In Table~\ref{tab:identity-ablation}, \module{V} denotes the \module{Verify}
stage, comprising early symbolic merging and the VLM category check.
Configuration (b) skips only \module{Split}.
Configuration (c) disables all same-mask agreement and VLM pair decisions
in \module{VLM Merge}, retaining \module{Split} and the complete \module{Verify} stage.
\module{Split} only (d) also disables early symbolic merging and the VLM
category check; the candidate baseline (e) additionally disables \module{Split}.
For substage diagnostics, (f) \module{S}+aux.\ retains early symbolic merging
but disables the VLM category check and \module{VLM Merge}.
Its Count/Dist./Dir.\ scores are 46.0/65.1/53.9\%, respectively.
Thus, (f)$\rightarrow$(c) tests the category check with early merging enabled,
whereas (d)$\rightarrow$(c) compares the complete \module{Verify} stage.
All configurations retain their configured counting \module{Fine Verify}
and common processing, including shared pre-merging, cross-instance
geometric deduplication, small-component filtering, relative voxel-size
filtering, and category-specific minimum-component filtering.
These common operations are retained when \module{V} is disabled.

\begin{table}[tbp]
\centering
\small
\setlength{\tabcolsep}{2.5pt}
\renewcommand{\arraystretch}{1.12}
\caption{Detailed construction switches and unanswered questions.
(a)--(e) match Table~\ref{tab:identity-ablation}; (f) retains only the early
merge within \module{Verify}. \module{S}/\module{M}: \module{Split}/\module{VLM Merge};
$\checkmark$/--: on/off.}
\label{tab:construction-switches}
\begin{tabular*}{\linewidth}{@{\extracolsep{\fill}}lccccrrr@{}}
\toprule
& \multicolumn{4}{c}{Switches} & \multicolumn{3}{c}{Unanswered}\\
\cmidrule(lr){2-5}\cmidrule(l){6-8}
Config. & \module{S} & \shortstack{Early\\merge} & \shortstack{VLM\\check} & \module{M} & Count & Dist. & Dir.\\
\midrule
\textbf{(a) Full pipeline} & $\checkmark$ & $\checkmark$ & $\checkmark$ & $\checkmark$ & 8 & 136 & 202\\
(b) \module{V+M} & -- & $\checkmark$ & $\checkmark$ & $\checkmark$ & 14 & 318 & 505\\
(c) \module{S+V} & $\checkmark$ & $\checkmark$ & $\checkmark$ & -- & 8 & 184 & 275\\
(d) \module{S} only & $\checkmark$ & -- & -- & -- & 9 & 218 & 349\\
(e) Baseline & -- & -- & -- & -- & 9 & 218 & 349\\
(f) \module{S}+aux. & $\checkmark$ & $\checkmark$ & -- & -- & 9 & 218 & 349\\
\bottomrule
\end{tabular*}
\end{table}

\paragraph{Evaluation protocol and comparison scope.}
The evaluation sets contain 1,091 counting, 1,232 absolute-distance, and 1,387 relative-direction questions, following the scoring rules in Appendix~\ref{app:metrics} with failed answers assigned zero credit within their subtypes.
The geometric tools in this comparison use category support; generated programs are held fixed, with no replanning or video fallback in the coverage diagnostic.

\paragraph{Error types and paired statistics.}
Table~\ref{tab:construction-switches} counts unanswered questions, separately from valid but incorrect answers.
Execution diagnostics distinguish missing references, absent programs, execution errors, and invalid answer formats.
For counting, under/overcount proportions use the complete 1,091-question denominator; MAE uses valid numerical predictions, with unanswered questions recorded separately.
Paired MAE compares the two configurations on the same questions, restricted to those with valid numerical predictions from both.
Per-question score changes use the official subtype weights.
These subset analyses assess answer quality when both configurations produce an answer; overall task scores still include all questions and assign zero credit to failed answers.

\paragraph{Coverage decomposition.}
Table~\ref{tab:coverage-decomposition} decomposes score changes on the complete evaluation set into contributions from questions answered by only one configuration (Coverage) and questions answered by both configurations (Joint).
Totals use the reported task scores; Coverage and Joint contributions are computed from paired predictions before rounding to one decimal place.

\begin{table}[tbp]
\centering
\small
\setlength{\tabcolsep}{3pt}
\caption{Paired geometric-score decomposition (percentage points). Configurations match Table~\ref{tab:construction-switches}; $\Delta N$: recovered ($+$) or lost ($-$) answers; --: unreported component.}
\label{tab:coverage-decomposition}
\begin{tabular*}{\linewidth}{@{\extracolsep{\fill}}lrrrr@{}}
\toprule
Task & $\Delta N$ & Coverage & Joint & Total\\
\midrule
\multicolumn{5}{@{}l}{(e) $\rightarrow$ (b): refinement without \module{Split}}\\
Distance & $-100$ & $-5.2$ & $+1.5$ & $-3.7$\\
Direction & $-156$ & $-7.4$ & $-0.2$ & $-7.6$\\
\addlinespace[2pt]
\multicolumn{5}{@{}l}{(f) $\rightarrow$ (c): enable VLM category check}\\
Distance & $+34$ & $+1.8$ & $+1.4$ & $+3.2$\\
Direction & $+74$ & $+3.9$ & $+0.4$ & $+4.3$\\
\addlinespace[2pt]
\multicolumn{5}{@{}l}{(c) $\rightarrow$ (a): enable \module{VLM Merge}}\\
Distance & $+48$ & $+2.8$ & -- & $+3.0$\\
Direction & $+73$ & $+3.1$ & -- & $+3.9$\\
\bottomrule
\end{tabular*}
\end{table}

\paragraph{Separation and consolidation in counting.}
On the 1,091-question counting set, \module{Split} reduces undercounts from 539 to 154. \module{Verify} and \module{VLM Merge} then reduce overcounts from 600 to 458 and 248, respectively. The complete pipeline raises counting MRA from 49.2\% for the candidate baseline to 70.1\%; Table~\ref{tab:counting-error-structure} reports the complete undercount and overcount distributions. Figure~\ref{fig:identity_refinement_s4} illustrates the operations on individual instances.

\begin{table}[tbp]
\centering
\small
\setlength{\tabcolsep}{3pt}
\caption{Counting-error structure on the 1,091-question set. Counts are numbers of under- and overestimated answers; MRA follows the official scoring protocol. Configurations match Table~\ref{tab:identity-ablation}.}
\label{tab:counting-error-structure}
\begin{tabular*}{\linewidth}{@{\extracolsep{\fill}}lrrr@{}}
\toprule
Configuration & Under & Over & MRA (\%)\\
\midrule
(e) Candidate baseline & 539 & 168 & 49.2\\
(d) \module{Split} & 154 & 600 & 46.2\\
(c) \module{Split}+\module{Verify} & 226 & 458 & 55.6\\
(a) Complete pipeline & 288 & 248 & 70.1\\
\bottomrule
\end{tabular*}
\end{table}

\begin{table*}[t]
    \centering
    \small
    \setlength{\tabcolsep}{4pt}
    \renewcommand{\arraystretch}{1.10}
    \caption{Default explicit-query assets and fallbacks for the \revsi{}
    main results. All object-based queries use 5\,cm + 1\,cm mixed-resolution memory without modifying it.}
    \label{tab:query-assets}
    \label{tab:impl-audit:queries}
    \begin{tabularx}{\linewidth}{@{}P{0.16\linewidth}P{0.34\linewidth}Y@{}}
    \toprule
    Query & Primary asset and operation & Ambiguity or fallback policy\\
    \midrule
    Count & All surviving instances in the 5\,cm + 1\,cm mixed-resolution memory.
    & \module{Fine Verify} for fine descriptions; retain \emph{Yes} and \emph{Unsure}.\\
    Absolute distance & Largest connected cluster within each bound instance;
    minimum surface distance.
    & Fall back for the entire pair to the largest retained cluster of each
    category.\\
    Relative distance & One bound anchor shared across bound candidate
    instances; rank minimum surface distances.
    & Fall back for the entire ranking to category distances; never mix
    instance and category distances.\\
    Object size & Extent estimation within a sole candidate instance.
    & Use the category-level procedure for ambiguity or invalid instance
    measurements; eight-frame VLM fallback for missing geometry.\\
    Relative direction & Instance-support centroids; require unanimous
    directions across all valid candidate configurations.
    & Use centroids of all retained category support if any configuration
    is invalid or directions disagree.\\
    Landmark sequence & Instance centroids with repeated references bound
    consistently; require a unanimous complete turn sequence.
    & Use category-centroid routes for invalid or disagreeing configurations.\\
    Room area & Precomputed scene-footprint cache, or the tracked scene
    point cloud.
    & Estimate the footprint when uncached; use occupied-grid area if the
    concave hull fails or is empty.\\
    \bottomrule
    \end{tabularx}
\end{table*}

\begin{figure*}[t]
 \centering
 \includegraphics[width=\linewidth]{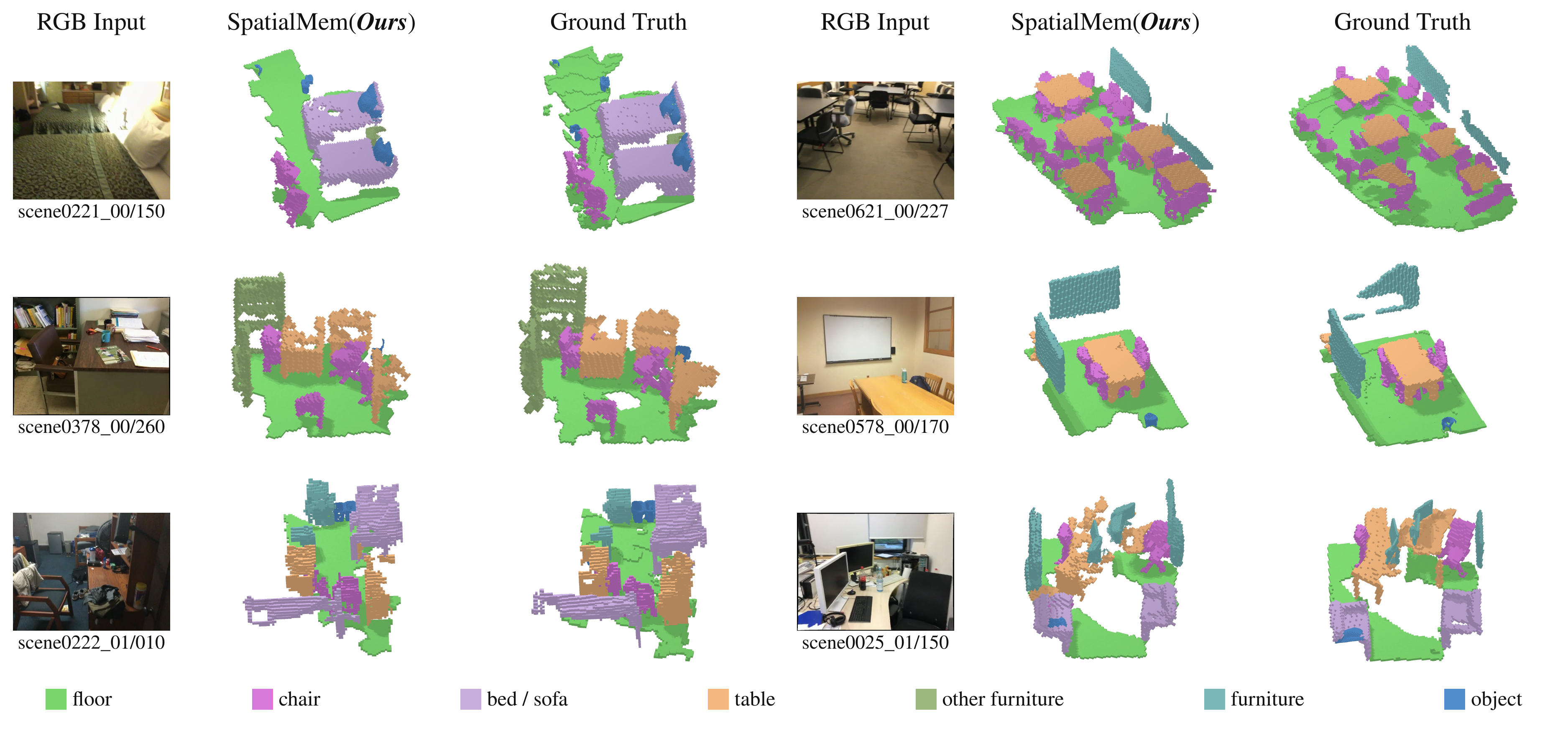}
 \caption{\textbf{Scene memory construction results.}
 Each group shows a representative RGB frame, the scene memory constructed by \ours{}, and the corresponding ground-truth geometry.
 Colors indicate semantic categories, using the same color scheme for our results and ground truth.}
 \label{fig:scene-memory-results-full}
\end{figure*}

\begin{figure*}[t]
 \centering
 \includegraphics[width=\linewidth]{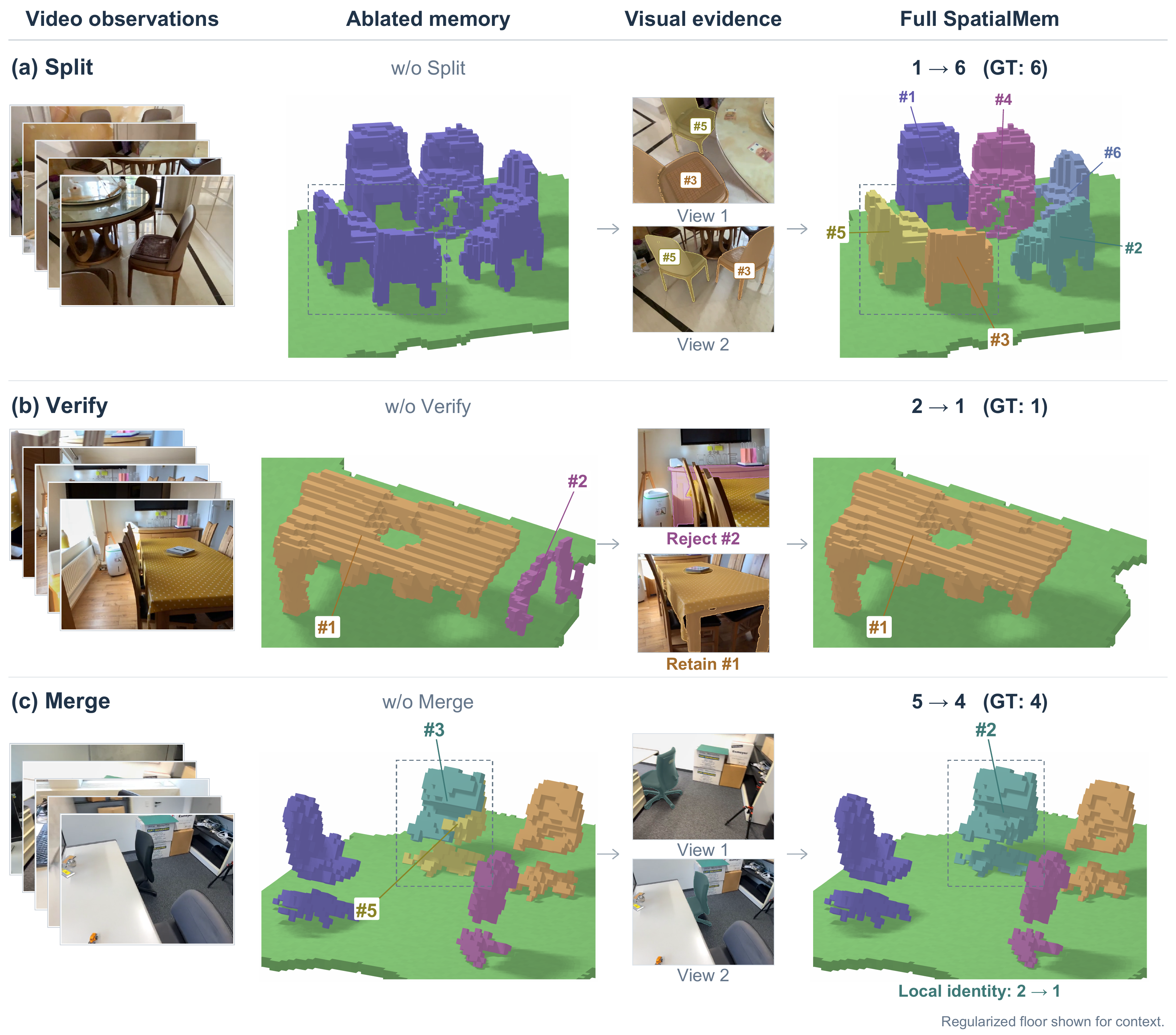}
 \caption{\textbf{Instance refinement in paired configuration comparisons.}
 Each row compares final instances from an ablation and Full SpatialMem; sampled RGB frames provide scene context and masked views provide object-level evidence.
 (a) \module{Split} separates adjacent chairs (1 $\rightarrow$ 6).
 (b) Construction-time \module{Verify} rejects table candidate \#2 and retains \#1 (2 $\rightarrow$ 1).
 (c) Post-verification \module{VLM Merge} consolidates two fragments of one chair (local identities: 2 $\rightarrow$ 1; scene count: 5 $\rightarrow$ 4).
 GT denotes ground truth.}
 \label{fig:qualitative-paired}
\end{figure*}

\paragraph{Candidate partitioning and query coverage.}
To examine the role of candidate partitioning in identity refinement, we compare configurations without \module{Split}. From candidate baseline (e) to \module{Verify}+\module{VLM Merge} (b), overcounts fall from 15.4\% to 6.5\%, undercounts rise from 49.4\% to 57.8\%, and counting MRA changes from 49.2\% to 48.9\%. Scores improve on 102 questions and decrease on 142, contributing approximately $+6.0$ and $-6.3$ percentage points to macro-averaged MRA; paired MAE on 1,077 jointly valid predictions rounds to 2.6 for both configurations.

Table~\ref{tab:coverage-decomposition} separates answer coverage from quality on jointly answered questions. For distance, 100 additional unanswered questions contribute $-5.2$ points, and the 914 jointly answered questions contribute $+1.5$ points, giving a total change of $-3.7$ points. The jointly answered subset scores 82.3\% for (b) and 80.3\% for (e). For direction, 156 additional unanswered questions contribute $-7.4$ points, while the joint component contributes $-0.2$ points, for a total of $-7.6$ points. These contributions are normalized over the complete evaluation sets.

The additional unanswered questions involve 69 scene--category pairs in which construction-time \module{Verify} rejected all 82 candidates, removing the category support required by the queries. This diagnostic illustrates how candidate partitioning affects query coverage after category verification.

\subsection{Connectivity under Mixed-Mask Observations}
\label{app:graph-boundary}
The overlap coefficient in Equation~\eqref{eq:split-graph} associates partial observations with larger support sets. Connected-component grouping also propagates associations transitively.
Consider disjoint object supports $A$ and $B$ and a mixed support $U=A\cup B$ from another view.
If both $A$ and $B$ satisfy the minimum intersection requirement, then
\begin{equation}
 \frac{|A\cap U|}{\min(|A|,|U|)}=1,
 \qquad
 \frac{|B\cap U|}{\min(|B|,|U|)}=1.
\label{eq:bridge-example}
\end{equation}
Thus, $A$ and $B$ can belong to the same connected component through $U$.
This mixed-mask path connects the two supports even when other views distinguish them.

\subsection{Query Assets and Execution Rules}
\label{app:impl-audit:queries}
\label{app:operations}
The following rules specify the explicit spatial programs used for the \revsi{} main
results. A frozen Qwen3-VL-32B planner generates Python programs that query the scene memory through read-only spatial operations and compute answers.
Programs execute with restricted builtins; numerical tasks return spatial
quantities, and multiple-choice tasks map operation outputs to answer
options. Table~\ref{tab:query-assets} summarizes the queried assets and
fallbacks. Instance-based computation uses bound object records; category
fallback uses the category support specified for each operation.

\paragraph{Name resolution and geometric preprocessing.}
We resolve object names by first matching them against the original map labels, then applying fine-to-coarse normalization and alias matching. Label lookup spans the shared 5\,cm + 1\,cm mixed-resolution memory.
Counting, distance, size, direction, and route queries use the corresponding instances and geometric support from this memory.
Geometric preprocessing uses a 0.15\,m connectivity radius, removes clusters
smaller than 50 voxels, and resolves cross-category overlap by removing the
smaller cluster when $|A\cap B|/\min(|A|,|B|)\geq0.30$.
If filtering empties a category, its original point set is restored.
Category-size prior filtering is disabled.

\paragraph{Distance definition and fallback geometry.}
For nonempty support sets $P_A,P_B$, the distance is
$d(A,B)=\min_{\mathbf p\in P_A,\,\mathbf q\in P_B}
\norm{\mathbf p-\mathbf q}_2$.
The points are voxel centers, so this is a discrete approximation to the
nearest distance between observed surfaces, not a center-to-center distance.
Instance-based distance uses the largest connected cluster \emph{within}
each selected instance, rather than selecting the largest object instance.
Category fallback instead selects the largest retained cluster of each
category, with selection performed at the category level.
Direction and route fallbacks use the centroid of \emph{all} retained
support of each category, not just its largest cluster.

\paragraph{Visual calls and read-only reuse.}
\module{Fine Verify} is query-time screening, distinct from construction-time
coarse-category \module{Verify}. It reads original and target-highlighted support
images and returns \emph{Yes}, \emph{No}, or \emph{Unsure}.
Counting performs this screening internally; it is not a separate planner operation. An instance below 800 voxels uses
the frame containing its highest-confidence observation. Larger instances
use at most three frames selected by voxel coverage and $45^\circ$
orientation diversity, stopping at 60.0\% cumulative coverage.
\module{Fine Verify} parsing may be retried twice, and decisions are cached by
dataset, scene, instance, and description. Screening changes only the current
answer. Distance disambiguation requires a unique \emph{Yes} and all other
responses to be \emph{No}, whereas counting retains \emph{Unsure}.
Construction-time \module{Verify} instead deletes persistent candidates on explicit
\emph{No}. The runner supports up to two replans after initial generation,
modifying only the program. Read-only execution does not rebuild or modify
persistent maps, while permitting support-image access and visual-model
calls.

\subsection{Metrics and Evaluation Sets}
\label{app:metrics}
We use the \textnormal{all\_frame} test split from the official Hugging Face release and follow its \textnormal{ReVSIMetric} evaluator.
The evaluator is pinned to \textnormal{torchmetrics-ext==0.3.2}, and the dataset to Hugging Face revision \href{https://huggingface.co/datasets/3dlg-hcvc/ReVSI/tree/e80b1cde454ab7e2783eff96277038e29e2b2dca}{\textnormal{e80b1cde}}.
\paragraph{Per-question scoring.}
All numerical targets in the 6,808-question evaluation set are positive.
For a numerical question $q$, the score is
\begin{equation}
 s_q=\frac{1}{10}
 \sum_{\theta\in\{0.50,0.55,\ldots,0.95\}}
 \ind{\frac{|\hat y_q-y_q|}{y_q}\le1-\theta}.
\label{eq:revsi-mra}
\end{equation}
The evaluator generates the ten thresholds with \textnormal{torch.linspace} in \textnormal{torch.float64} and uses the inclusive comparison shown above.
Thus, $s_q\in\{0,0.1,\ldots,1\}$; numerical parsing failures receive zero credit.
For a fixed target, equal under- and overestimates receive the same score.
Relative error strictly above 50.0\% scores zero, whereas exactly 50.0\% retains 10.0\% credit; threshold intervals create score plateaus.
Invalid answers and valid but sufficiently inaccurate numerical answers can both score zero and are recorded separately in diagnostics.
Multiple-choice questions use case-insensitive exact matching of the parsed option letter, with $s_q\in\{0,1\}$.

\paragraph{Task-macro aggregation.}
Let $\mathcal B_t$ denote the official subtypes of task $t$, and $\mathcal D_{t,b}$ the complete question set for subtype $b$, including failed answers.
Task scores and the seven-task average are
\begin{equation}
\begin{aligned}
 S_t&=\frac{100}{|\mathcal B_t|}\sum_{b\in\mathcal B_t}
 \frac{1}{|\mathcal D_{t,b}|}\sum_{q\in\mathcal D_{t,b}}s_q,\\
 \mathrm{Avg}&=\frac{1}{7}\sum_{t=1}^{7}S_t.
\end{aligned}
\label{eq:revsi-aggregation}
\end{equation}
Counting and room size each average single and multiple subtypes equally; relative distance averages closest and farthest equally.
Relative direction averages the four forward/backward $\times$ easy/hard subtypes equally.
Absolute distance, object size, and route each have one subtype.

\paragraph{Answer parsing and units.}
The evaluator trims surrounding whitespace, retains the first space-delimited token, and removes trailing periods before parsing a numerical answer or matching an option letter.
Number words, comma-formatted numbers, units, and synonyms receive no additional normalization.
Counting uses unitless counts; absolute distance uses meters; object size uses the longest side in centimeters; and room size uses square meters.
Relative distance, relative direction, and route return option letters.

\paragraph{ReVSI benchmark.}
\label{app:benchmark-choice}
We use the official \revsi{} release for spatial understanding. ReVSI reannotates objects and geometry against raw videos, regenerates and manually verifies questions, controls answer-distribution bias, and provides visibility-matched evaluation at 16, 32, 64, and all frames~\citep{revsi,vsibench}. We evaluate its \textnormal{all\_frame} seven-task set of 6,808 questions across 380 scenes drawn from ScanNet v2~\citep{scannet}, ScanNet++ v2~\citep{scannetpp}, ARKitScenes~\citep{arkitscenes}, 3RScan~\citep{rio}, and MultiScan~\citep{multiscan}.

\subsection{Scene Memory Construction Results}
\label{app:scene-memory-results}
Figure~\ref{fig:scene-memory-results-full} shows the constructed scene memory for six additional scenes, complementing the instance-level refinement examples in Appendix~\ref{app:qualitative}.

\subsection{Additional Qualitative Evidence}
\label{app:qualitative}

\paragraph{Visual evidence.}
Figure~\ref{fig:qualitative-paired} compares final construction outputs, with context frames, masks, visual decisions, and voxel geometry.
In the \module{Split} example, the no-\module{Split} configuration represents the observed chair geometry as one instance, while the complete pipeline separates it into six.
The category-verification example removes a misclassified table candidate, and the merging example consolidates two fragments of one chair.
The merging example uses a shared VSI-Bench video cache; its associated question records refer to \revsi{} videos. It illustrates the consolidation of fragments belonging to one object.

\section{Latent Injection: Architecture and Training Protocol}
\label{app:latent}
\subsection{Object Encoding and Shared Readout}
\label{app:latent:encoding}
Figure~\ref{fig:latent-architecture} summarizes the object encoder and shared memory readout. Each object representation contains structured attributes and, when available, an appearance descriptor from the frozen Qwen3-VL visual encoder.

\begin{figure*}[t]
 \centering
 \includegraphics[width=\linewidth]{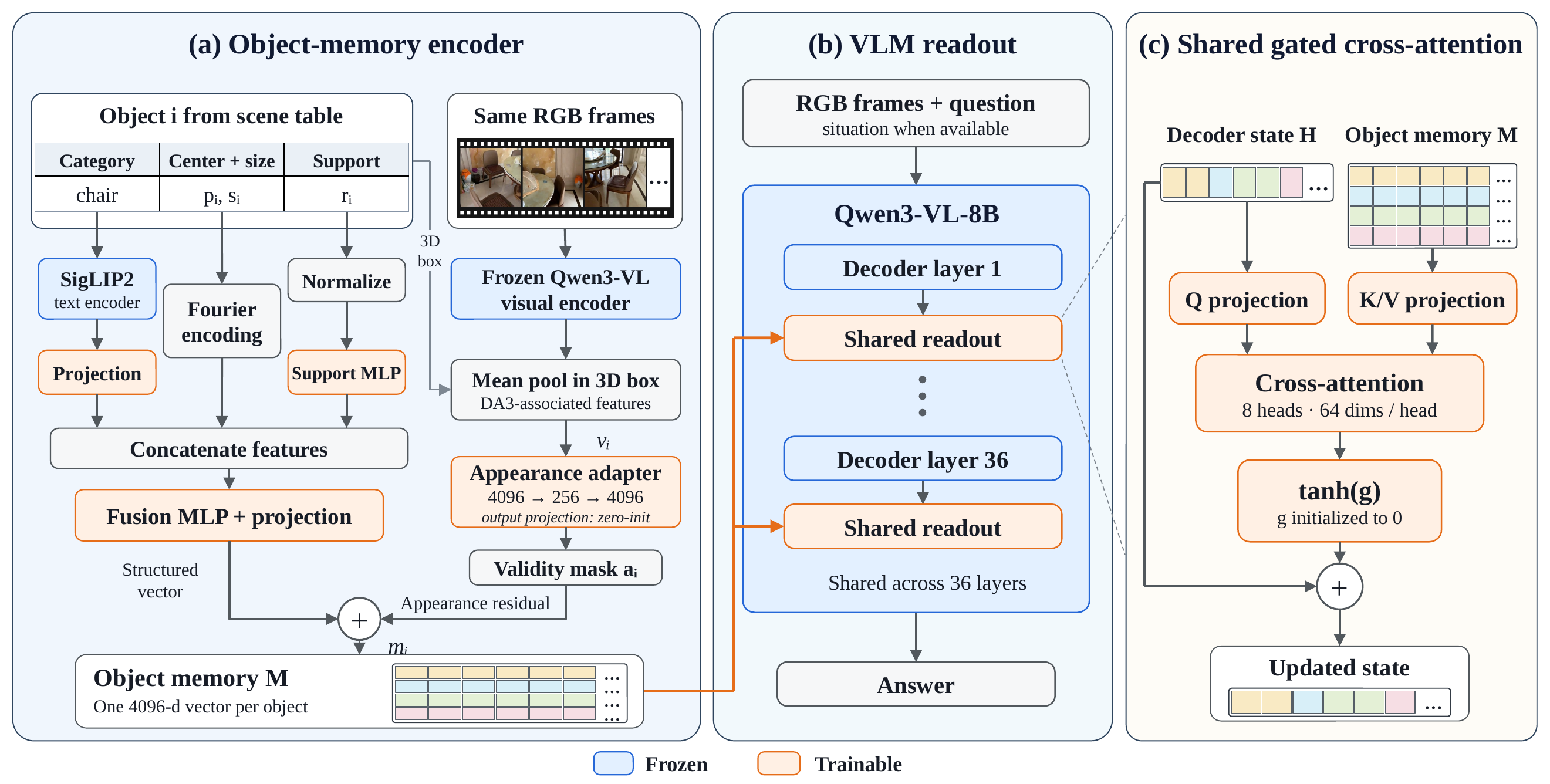}
 \caption{\textbf{Learned object-memory readout.}
 \textbf{(a)} Structured attributes and pooled appearance form one memory vector per object. Frozen Qwen3-VL visual features are pooled within instance boxes; the trainable appearance adapter adds a masked residual to the structured representation.
 \textbf{(b)} The frozen VLM reads these vectors after each decoder layer through a shared readout.
 \textbf{(c)} Decoder states supply queries and object memory supplies keys and values to gated cross-attention.
 The appearance-output projection and shared readout gate are initialized to zero.}
 \label{fig:latent-architecture}
\end{figure*}

\paragraph{Structured row encoding.} For an object with category $c_i$, center $\mathbf p_i$, size $\mathbf s_i$, and observation support $\mathbf r_i$, the structured branch computes

\begin{equation}
\begin{aligned}
\mathbf h_i&=\operatorname{MLP}_{s}\!\bigl(
[W_c\phi(c_i)\Vert\gamma(\mathbf p_i)\Vert\gamma(\mathbf e_i)\\
&\qquad\Vert\pi_i\Vert\gamma(\mathbf s_i)\Vert
\operatorname{MLP}_{r}(\widetilde{\mathbf r}_i)]\bigr),\\
\mathbf m_i^{s}&=W_p\mathbf h_i+\mathbf b_p.
\end{aligned}
\label{eq:encoder}
\end{equation}

Here, $\phi$ is the centered 1,152-dimensional category embedding from a frozen SigLIP2 text encoder~\citep{siglip2}, projected to 128 dimensions. The support branch maps four normalized fields to 256 dimensions: supporting-frame count and voxel count use log normalization, mean depth confidence uses a fixed scale, and coverage is a binary indicator. The fusion MLP has widths 502, 512, and 1,024, followed by projection to the VLM hidden dimension $D=4096$. Layer normalization follows both fusion linear layers, with GELU between them. For each coordinate vector, the positional encoding is

\begin{equation}
\begin{aligned}
\gamma(\mathbf x)&=\left[\sin(2^k\pi\mathbf x/R),\cos(2^k\pi\mathbf x/R)\right]_{k=0}^{5}\\
&\quad\Vert\mathbf x/R,\qquad R=8\,\mathrm m.
\end{aligned}
\label{eq:fourier}
\end{equation}

We set the observer-relative inputs $\mathbf e_i=\mathbf 0$ and pose-confidence inputs $\pi_i=0$ throughout training and inference. Learned placeholder vectors represent coarse categories with no stored instances; these rows receive no appearance residual.

\paragraph{Instance appearance pooling.} Let $\mathbf f_{tu}\in\mathbb R^{4096}$ be a frozen Qwen3-VL merger feature at spatial token $u$ in frame $t$, and let $\mathbf x_{tu}$ be its associated 3D location from predicted DA3 geometry. Appearance pooling uses the same RGB frames as the QA branch: 24 during training and 32 at evaluation. With valid geometric support $b_{tu}$, define

\begin{equation}
\begin{aligned}
\Omega_i&=\{(t,u): b_{tu}=1,\ |\mathbf x_{tu}-\mathbf p_i^{q}|\leq\mathbf s_i^{q}/2\},\\
\mathbf v_i&=\frac{1}{|\Omega_i|}\sum_{(t,u)\in\Omega_i}\mathbf f_{tu}
\qquad (|\Omega_i|>0).
\end{aligned}
\label{eq:appearance-pooling}
\end{equation}

where the inequality is componentwise and $(\mathbf p_i^{q},\mathbf s_i^{q})$ is the instance box in the coordinate system used for feature association. Pooling uses this box before coordinate normalization and global scale or yaw augmentation. During training, it is a perturbed GT-derived box or a simulated false-positive box; at inference, it comes from a predicted instance. The same spatial inclusion rule associates frozen visual features with each instance.

If no valid patch falls inside the box, or a predicted box is invalid, we set $a_i=0$ and $\mathbf v_i=\mathbf 0$; otherwise $a_i=1$. Missing-category placeholders also have $a_i=0$. The appearance residual is

\begin{equation}
\mathbf m_i=\mathbf m_i^{s}
+a_iW_{v2}\operatorname{GELU}\!\left(W_{v1}\operatorname{LN}_{\mathrm{fixed}}(\mathbf v_i)\right).
\label{eq:appearance-residual}
\end{equation}

The normalization has no learned affine parameters. Both visual projections are bias-free, with dimensions $4096\rightarrow256\rightarrow4096$; the second projection is initialized to zero. This branch adds 2,097,152 trainable parameters and preserves one memory vector per row. The complete object encoder has 7,310,976 trainable parameters, including the appearance adapter and structured branch; frozen text-embedding buffers are excluded.

\paragraph{Shared gated cross-attention.} The memory matrix $\mathbf M\in\mathbb R^{N\times4096}$ is read after each of the 36 decoder layers. The shared readout uses eight attention heads with total projected dimension 512 and per-head dimension $d_h=64$. For head $h$,

\begin{equation}
\begin{aligned}
\mathbf A_h^{(\ell)}&=\operatorname{softmax}_{\mathrm{row}}\!\left(
\frac{(\mathbf H^{(\ell)}W_Q^h)(\mathbf M W_K^h)^\top}{\sqrt{d_h}}+\mathbf B\right),\\
\widetilde{\mathbf H}^{(\ell)}&=\mathbf H^{(\ell)}+\tanh(g)\,
\underset{h=1,\ldots,8}{\operatorname{Concat}}\!\left[
\mathbf A_h^{(\ell)}(\mathbf M W_V^h)\right]W_O.
\end{aligned}
\label{eq:readout-expanded}
\end{equation}

The padding mask $\mathbf B$ is zero for valid rows and masks padded rows. All projection matrices and the scalar gate $g$ are shared across decoder layers. The gate is initialized to zero, so the memory branch initially leaves the frozen decoder's outputs unchanged. The readout has 8,388,609 trainable parameters, giving 15,699,585 trainable parameters in total. Qwen3-VL, including its visual encoder, remains frozen.

\subsection{Training with Targeted Row Interventions}
\label{app:latent:training}
We train the readout to assign lower answer NLL to the original memory than to targeted memory interventions.
We match category names in the training answer first, followed by the question text alone, accounting for singular and plural forms and preferring longer category names. We select the first matched category with instance rows in the current table and include all of its rows in the target set $\mathcal T$. Donor rows come from another physical scene within the mini-batch on the same device, excluding scans of the same ScanNet scene with different suffixes.

For each target row, category, center, appearance descriptor, and visual-validity flag are copied jointly from the same donor row, keeping the substituted category and appearance aligned. Size, observation support, and other untargeted fields remain unchanged. Both branches retain the original video, question, and training answer.

Let $\ell^+$ and $\ell^-$ be positive- and negative-branch NLLs, each averaged over the question's answer tokens. For a valid intervention, the objective is

\begin{equation}
\mathcal L=\ell^++\lambda\operatorname{ReLU}\!\left(
1-\left[\ell^--\operatorname{sg}(\ell^+)\right]\right),
\qquad\lambda=0.2.\label{eq:row-intervention}
\end{equation}

Stop-gradient applies only to the positive loss inside the margin. Samples without target rows, a valid donor, or an actual category or center change contribute only their positive NLL. The margin is averaged over valid interventions. Training answers guide intervention-target selection. At inference, memory is constructed from video and the model generates an answer from the question, video, and memory.

\subsection{Training and Inference Protocol}
\label{app:impl-audit:learning}
\label{app:latent:protocol}
\paragraph{Training data and supervision.} We use 50,891 training questions from \sqa{} and \scanqa{} across 512 physical scenes: 26,339 questions contain a situation description and 24,552 do not. A separate set of six training-split scenes, containing 460 questions, is held out for development. These scenes are excluded from optimization and calibration. The training scenes do not overlap with the 102 distinct scenes covered by the \sqa{} test and \scanqa{} validation sets. Memory-module initialization follows Appendix~\ref{app:latent:encoding}. QA answers and training-scene GT object boxes provide supervision. Observer-relative and pose-confidence inputs are zero for both datasets during training as well as inference.

\paragraph{Optimization.} We train for two epochs on eight GPUs, with batch size two per device and gradient accumulation four. The effective batch size is 64 positive examples, and training comprises 1,592 optimization steps. We freeze Qwen3-VL-8B-Instruct and optimize the object encoder, appearance adapter, and shared readout. The learning rate is $5\times10^{-5}$, with 47 warmup steps and cosine decay. AdamW uses $\beta_1=0.9$, $\beta_2=0.999$, and weight decay 0.01; the readout gate is exempt from weight decay. Training uses bf16 and gradient checkpointing without gradient clipping, with seed 1234. Training uses 24 frames and evaluation uses 32; both use the situated prompt formulation and a short-answer instruction.

\paragraph{Synthesizing training tables.}\label{app:latent:synthetic-tables} We perturb training-scene GT boxes to simulate imperfect perception. Instances are retained using category-specific recall rates. Their centers receive isotropic displacements whose magnitudes are resampled from empirical matched-instance errors, except for a large-error branch with probability 0.01573, which samples a magnitude uniformly from $[0.75,2.0]$ m. Categories with insufficient matched observations use the global error distribution. Each size dimension receives independent log-normal noise with log-standard deviation 0.41696. For category $c$, a spurious-instance count is sampled from $\operatorname{Poisson}(\rho_c n_c)$, where $\rho_c$ is its calibrated spurious-instance rate and $n_c$ its retained instance count. Spurious instances are placed using empirical false-positive displacement statistics, constrained to the scene bounds, and receive dimensions sampled from retained instances of the same category. A scene-wide scale factor is drawn as $s=\exp(\epsilon)$, with $\epsilon\sim\mathcal N(0,0.064324^2)$, and applied about the center of the scene bounding box's bottom face.

\paragraph{Observation-support fields.} We synthesize observation-support fields from empirical perception statistics. For retained instances outside the large-error branch, supporting-frame counts, mean depth confidence, and coverage indicators are jointly sampled from the matched-instance pool. Voxel count is sampled from a regression in log space on box volume, with Gaussian residual noise. For spurious instances and the large-error branch, the complete observation-support vector is sampled jointly from the false-positive pool.

\paragraph{Visual features for perturbed instances.} Training instances are constructed from GT object boxes by simulating missed detections, center and size errors, and false positives. We cache frozen Qwen3-VL merger features from the same 24 RGB frames used for QA. DA3 predicts depth and camera poses offline; the training-scene GT camera trajectory aligns the resulting 3D patch coordinates to the GT-box coordinate system. For each instance, valid patch features inside its query box are mean-pooled after instance perturbation and false-positive insertion, but before scene-wide scale or yaw augmentation. The same rule applies to retained and spurious instances. Rows with no valid associated patches keep their structured attributes and receive a zero appearance descriptor with an invalid flag. The structured branch is used for all training examples. For 52 scenes without valid DA3 visual associations, the appearance branch is masked.

\paragraph{Normalization and calibration.} After synthesis, we center the horizontal bounding box of instance centers and subtract the lowest instance-center height. Training applies random yaw to center coordinates without recomputing the size fields. The corruption seed depends on scene, epoch, and sample index. Perception-error statistics and observation-support pools are estimated from 24 training scenes, excluding the development and evaluation scenes. Training-scene annotations and camera trajectories align and calibrate these training assets. The visual-feature query coordinates are preserved before the global scale and coordinate augmentations, keeping pooled appearance associated with the intended unaugmented RGB observations.

\paragraph{Inference memory and observation budgets.} The VLM receives 32 RGB frames, the question, the situation description when available, and the short-answer instruction. Object memory is constructed from predicted video geometry using 300 RGB frames per \sqa{} scene and 295--300 per \scanqa{} scene. Appearance pooling and direct QA share the same 32 RGB frames. At inference, feature association uses predicted DA3 geometry and the boxes of predicted instances. Predicted camera interpolation and depth reprojection associate the selected QA views with the reconstruction. The visual-validity mask identifies supported geometry and valid instance boxes. Inference memory and its normalization are derived from predicted video geometry, with no GT boxes, camera poses, or observer poses supplied.

The table covers 14 coarse categories, including placeholders for categories without stored instances, with at most 96 rows. When the budget is exceeded, instance rows are removed in ascending order of voxel count until the table, including placeholders, fits the budget; the order of retained rows is preserved. Inference centers the horizontal bounds of predicted instance centers and subtracts their lowest height, with no yaw augmentation. All predicted instances retain structured representations, with the appearance branch masked where unavailable. Generation is greedy with a maximum of 16 new tokens.

\paragraph{QA metrics.} \sqa{} test contains 3,519 questions, and \scanqa{} validation contains 4,675 questions. We compute generative exact match after answer canonicalization; \scanqa{} predictions are matched against the reference-answer set. Our \sqa{} ER1 follows the SpatioLM answer-cleaning and bidirectional substring-matching implementation using the first reference answer. For our runs, \scanqa{} CIDEr uses \texttt{pycocoevalcap} with simplified PTB-like punctuation normalization and is scaled by 100. Table entries are rounded to one decimal place, and reported gains are computed before rounding.

\paragraph{External comparison conventions.} Table~\ref{tab:sqa} lists external scores under their reported metric implementations and input protocols. ER1 denotes refined exact match, also called EM-R1 or EM-R; EM-1 denotes top-1 exact match. Input identifies primary scene inputs, and QA frames counts views supplied to the question-answering branch. Table notes record additional preprocessing inputs, including the reconstruction and camera parameters used by GPT4Scene. All methods also receive task text. SpatialPrompting uses depth for keyframe selection and supplies RGB keyframes and camera-pose text to the VLM. 3D-IDE uses LLaVA-Video-7B-Qwen2 with geometric supervision during training and RGB-only inference~\citep{3dide}. SpatioLM denotes the SenseNovaSI-8B configuration with 48 RGB frames~\citep{spatiolm}; the \sqa{} EM and ER1 values and \scanqa{} CIDEr are taken from that paper, which does not report \scanqa{} EM-1 for the listed configuration.

\section{Latent Injection: Additional Diagnostics}
\label{app:ablation}
\subsection{Scene-Memory and Visual-Input Interventions}
\label{app:diag:main}
Table~\ref{tab:diag} applies inference-time input interventions to the trained readout from Table~\ref{tab:sqa}. The scene table contains the categories, geometry, observation support, and appearance features of objects constructed from the input video. All memory-input conditions share the same trained object encoder, appearance adapter, readout, and backbone. The no-memory row records backbone performance without the trained readout.

\paragraph{Constant and fixed-category tables.}
The constant table retains the original row count and fills every row with the same predicted chair record, including its structured attributes, appearance, instance-presence flag, and visual-validity flag.

Fixed-category tables replace scene-specific records with preset object prototypes, while retaining the original row count and the distinction between instance and placeholder rows. Categories, sizes, appearance, and visual-validity flags cycle through the prototypes; instance centers follow a fixed grid, and remaining fields use fixed values. In Table~\ref{tab:diag}, ``Incorrect table (1 category)'', ``Fixed 2 categories'', and ``Fixed 5 categories'' use one, two, and five preset categories, respectively; the number denotes category count, not object-instance count. For \sqa{}, the category sets are \{chair\}, \{backpack, bottle\}, and \{backpack, bottle, chair, table, whiteboard\}; for \scanqa{}, they are \{chair\}, \{chair, refrigerator\}, and \{chair, refrigerator, sink, table, trash can\}.

\paragraph{Scene-table readout at fixed model weights.} With normal RGB input, the scene table exceeds the constant table by 20.0 percentage points on \sqa{} and 7.6 on \scanqa{}, and exceeds each fixed-category table. The original object memory achieves the highest EM among all tested memory replacements, with both RGB and black VLM frames. These replacements intervene on the object record as a whole, jointly changing its structured and appearance fields.

\paragraph{Object memory and direct visual observations.} Black frames replace the VLM's 32 RGB inputs with black images of the same dimensions, while retaining the corresponding memory and its appearance features. With black frames, the scene table exceeds the constant table by 17.3 percentage points on \sqa{} and 5.1 on \scanqa{}. Holding that memory fixed, restoring RGB frames raises EM by 14.6 and 12.2 points, respectively. 

\paragraph{Implementation.} All runs use PyTorch 2.6.0+cu124. Model weights and intervention code are shared across runs.

\section{Ethics and Reproducibility}
\label{app:ethics-reproducibility}
\subsection*{Ethics Statement}
\label{sec:ethics}
To the best of our knowledge, this work does not raise any specific ethical concerns.

\subsection*{Reproducibility statement}
\label{sec:reproducibility}
The main text specifies the scene-memory representation, identity-repair algorithm, and read-only query interfaces.
Appendix~\ref{app:impl} details implementation settings and execution semantics; Appendix~\ref{app:metrics} records the \revsi{} evaluator and dataset versions, scoring rules, task-macro aggregation, and per-subtype sample counts and task-level results.
Error-type and query-coverage diagnostics use paired per-question predictions, execution traces, and construction-time \module{Verify} logs (Appendix~\ref{app:identity-ablation}).
Appendices~\ref{app:latent} and~\ref{app:ablation} document the object encoder and appearance pooling, the training and inference protocols, metric implementations, and scene-memory and visual-input interventions.

\clearpage
\end{cbunit}
\end{document}